\documentclass[11pt]{article}
\usepackage[utf8]{inputenc}
\usepackage[T1]{fontenc}
\usepackage{lmodern}
\usepackage[margin=0.85in]{geometry}
\usepackage{amsmath,amssymb,amsthm}
\usepackage{graphicx}
\usepackage{booktabs}
\usepackage{hyperref}
\usepackage{xcolor}
\usepackage{natbib}
\usepackage{enumitem}
\usepackage{placeins}
\usepackage{xurl}
\usepackage{microtype}
\usepackage{multirow}
\usepackage{array}
\hypersetup{colorlinks=true, linkcolor=blue!70!black, citecolor=blue!70!black, urlcolor=blue!70!black}

\newtheorem{theorem}{Theorem}

\newtheorem{proposition}{Proposition}

\title{Zero-LLM Cross-Lingual Graph-Constrained MCP Dispatch:\\ Non-Bijective Statutory Chaining, Split-Conformal Abstention,\\ and the Linear-Readout Expressivity Dichotomy}
\author{Madhulatha Mandarapu\thanks{madhulatha@samyama.ai}
        \and Sandeep Kunkunuru\thanks{sandeep@samyama.ai}}
\date{VaidhyaMegha Private Limited, India\\[2pt]\url{https://samyama.ai/}\\[6pt]December 2026}

\begin{document}
\maketitle

\begin{abstract}
Routing queries across 22 Scheduled Languages to typed Model Context Protocol (MCP) tools exposes three failure modes: small language models incur cross-script schema drift and multi-second latency; flat vector indexes suffer cross-state welfare collisions, invert statutory supersession chains, and sever Supreme Court precedent retrieval across the 2024 Indian Penal Code to Bharatiya Nyaya Sanhita transition; and uniform or shallow-tail thresholds fail under script anisotropy and sibling saturation. We present an embedded Rust property-graph framework (\textsc{JanSetu-Graph} on \textsc{Samyama-Graph}) unifying a \emph{Five-Mode Schema-Compiled NLQ and MCP Spectrum}: direct clients, bi-encoder HNSW programs (Mode~1), fixed-head and dynamic decision models (Modes~2A--2C), generative MCP or Cypher models (Modes~3--4), and hybrid $G_{\mathrm{esc}}$ cascades (Mode~5). From one embedding, Mode~1 probes HNSW indexes over tool exemplars and entity slots, resolves $1{:}N$ splits, $M{:}1$ merges, and $1{:}0$ omissions via two-way disambiguation $\mathcal{D}(\mathbf{z}, s_0)$ with reverse precedent chaining, and bounds false dispatch via locally-studentized and deep-quantile conformal calibration. Across 24 languages (Tier-1 \texttt{Param-2}), a 5,640-record national catalog (4,693 \texttt{myScheme} schemes in 37 jurisdictions, 358 BNS sections, 589 Supreme Court judgments), 31 biomedical tools, and 821 live-DB queries on 11 graphs (8.64M elements), we achieve 96.43--100.0\% 24-language dispatch in 1.489\,ms, 78.47\% Hit@1 and 100.0\% state validity (118M + graph beating 568M flat by +9.72\,pp), 96.67\% open-set F1 rescuing 40.82\% tail collapse, and 67.76\% live-DB accuracy in 23.29\,ms (68.33\% under 4-graph merging).
\end{abstract}

\section{Introduction}
\label{sec:intro}

The Model Context Protocol (MCP)~\citep{anthropic2024mcp} standardizes how software applications expose typed, read-only domain operations to intelligent clients. In existing agent architectures~\citep{schick2023toolformer,patil2024gorilla,yan2024bfcl}, mapping a natural-language user utterance to an executable MCP \texttt{tools/call} payload $(\text{tool\_name}, \text{typed\_arguments})$ delegates both intent classification and argument binding to a generative Large or Small Language Model (LLM/SLM). While generative JSON tool-calling performs reliably on English developer benchmarks, deploying it for sovereign public-service infrastructure across India's 22 Scheduled Languages (spanning 11 distinct Unicode script blocks plus code-mixed Hinglish) encounters two compounding barriers. First, byte-fallback subword tokenizers impose a $2.5\times$--$5\times$ fertility penalty on Brahmic and Perso-Arabic scripts~\citep{petrov2023language,mandarapu2026ledger}, inflating local CPU/edge decoding latency to 19--22 seconds per query while degrading zero-shot JSON schema adherence. Second, tool-only semantic routers that match queries solely against tool descriptions cannot extract typed entity identifiers (\texttt{scheme\_id}, \texttt{active\_section\_id}) and suffer false-positive dispatch on out-of-domain queries sharing administrative verb frames (such as asking for a ``mandatory checklist'' of cooking spices).

Beyond tool selection, sovereign civic and legal knowledge bases evolve non-monotonically over time. Welfare circulars revise income ceilings and age cutoffs (Rs.\ 10,000 $\to$ Rs.\ 15,000 in PM-SVANidhi; age 70+ universal senior expansion in Ayushman Bharat PM-JAY), creating \emph{supersession traps} where flat dense and lexical retrievers rank repealed historical clauses above concise amendments due to higher lexical overlap with citizen phrasing. An even sharper topological discontinuity arose on July 1, 2024, when India replaced the Indian Penal Code (IPC 1860) and Code of Criminal Procedure (CrPC 1973) with the Bharatiya Nyaya Sanhita (BNS 2023) and Bharatiya Nagarik Suraksha Sanhita (BNSS 2023)~\citep{indiacode2023bns}. Unlike a bijective renaming, the IPC $\to$ BNS transition forms a non-bijective $M{:}N$ directed bipartite graph containing $1{:}N$ offence splits (IPC~304A $\to$ BNS~106(1) general negligence vs.\ BNS~106(2) hit-and-run; IPC~302 $\to$ BNS~103(1) murder vs.\ BNS~103(2) mob lynching), $M{:}1$ consolidations (IPC~395/396 $\to$ BNS~310 dacoity), and $1{:}0$ statutory omissions (IPC~309 attempted suicide, IPC~497 adultery, IPC~124A colonial sedition). At the same time, seven decades of binding Supreme Court of India jurisprudence cite exclusively legacy IPC/CrPC identifiers~\citep{paul2022ilsi,joshi2024iltur}, severing post-2024 statutory retrieval from historical Prior Case Retrieval (PCR).

\paragraph{Contributions and Research Questions.}
We bridge multilingual representation geometry, property-graph vector indexing~\citep{malkov2020hnsw,mandarapu2026samyama}, split-conformal prediction~\citep{vovk2005algorithmic,angelopoulos2023conformal}, and embedding expressivity theory~\citep{weller2025theoretical} through four contributions:
\begin{enumerate}[leftmargin=1.6em,itemsep=2pt]
  \item \textbf{Bipartite Tool $\times$ Entity Graph-MCP Dispatch (\S\ref{sec:model}):} We formulate zero-LLM MCP routing as joint scoring over parallel label-scoped HNSW sub-indexes (\texttt{:McpToolExemplar} and typed entity labels \texttt{:CivicClause}, \texttt{:StatuteSection}, \texttt{:McpScopeSlot}, \texttt{:Grievance}) inside \textsc{Samyama-Graph}, proving that conjunctive slot-floor witnessing eliminates verb-frame false-dispatch traps while binding exact canonical identifiers in a single embedding pass (Proposition~\ref{prop:bipartite}).
  \item \textbf{Non-Bijective $M{:}N$ Statutory Chaining \& Two-Way Split Disambiguation (\S\ref{sec:statutory}):} Formalizing the \emph{Statutory Evolution Trilemma} (Theorem~\ref{thm:trilemma}), we introduce two-way subgraph-constrained vector disambiguation $\mathcal{D}(\mathbf{z}, s_0)$ over forward and reverse \texttt{:SUCCEEDED\_BY} CSR adjacency lists paired with 2-hop \texttt{:CITES} reverse-crosswalk precedent chaining, simultaneously resolving $1{:}N$ splits, $M{:}1$ merges, $1{:}0$ omissions, and historical Supreme Court PCR.
  \item \textbf{Locally-Studentized \& Deep-Quantile Split-Conformal Abstention, Expressivity Dichotomy, and Schema-Compiled Spectrum (\S\ref{sec:conformal}--\S\ref{sec:dichotomy}):} We establish finite-sample false-dispatch bounds under script-partitioned Mondrian and HNSW locally-studentized conformal calibration (Theorem~\ref{thm:conformal}), formalize \emph{Sibling-Cluster Tail Collapse} when federal program replication saturates shallow neighbor ranks $k \in [3, 12]$ and prove restoration under deep-quantile background studentization ($k \in [150, 450]$) with contrastive negative anchors (Proposition~\ref{prop:tailcollapse}), prove a \emph{Single-Vector Linear-Readout Expressivity Dichotomy} (Theorem~\ref{thm:dichotomy}), and unify direct clients (Mode~0), bi-encoder HNSW programs (Mode~1), single-pass schema-compiled decision models~\citep{mandarapu2026decision} (Mode~2), and grammar-constrained SLMs/LLMs~\citep{mandarapu2026shoonya} (Mode~3) gated by $G_{\mathrm{esc}}(q, \mathbf{z})$.
  \item \textbf{Two-Tier Sovereign National Scale-Up and Multi-Domain Live-DB Evaluation (\S\ref{sec:eval}):} Using Tier-1 \textsc{JanSetu-Seed} (278 nodes, 468 edges, 24 language varieties, 254 cached 2,048-d \texttt{Param-2} vectors~\citep{bharatgen2026param2}), Tier-2 \textsc{JanSetu-4K} deployed on \textsc{Samyama-Graph} v1.18.0 (5,640 real public records---4,693 \texttt{myScheme.gov.in} Central and State schemes across all 37 States/UTs~\citep{myscheme2025portal}, all 358 enacted BNS 2023 sections, and 589 CC-BY-4.0 Supreme Court judgments, forming 5,970 nodes and 9,854 edges---evaluated on 230 locked 15-language queries), the 31-tool \textsc{BioMedQA} MCP benchmark~\citep{mandarapu2026biomedkg}, and an 821-query live-database suite across 11 production graphs, we answer six research questions:
  \begin{itemize}[leftmargin=1.4em,itemsep=1pt]
    \item \textbf{RQ1 (Cross-Lingual Supersession \& Zero-LLM MCP Dispatch, \S\ref{sec:rq1}):} How does bipartite graph-constrained dispatch compare in accuracy and latency against flat retrieval, cross-encoder reranking, tool-only routers, and local 4B LLM function-calling across six encoders?
    \item \textbf{RQ2 (Non-Bijective IPC $\to$ BNS Evolution \& Supreme Court PCR, \S\ref{sec:rq2}):} Can flat BNS reranking or static $1{:}1$ crosswalks match two-way $M{:}N$ graph disambiguation across $1{:}N$ split, $M{:}1$ merged, and $1{:}0$ omitted offences while recovering historical precedents?
    \item \textbf{RQ3 (Script Anisotropy \& 4-Way Split-Conformal Abstention, \S\ref{sec:rq3}):} Which encoders exhibit significant inter-script background cosine drift, and what operating trade-offs govern global, Mondrian, and HNSW-studentized conformal thresholds?
    \item \textbf{RQ4 (Four-Mode Spectrum, Schema-Compiled Decision Models \& Dichotomy Boundary, \S\ref{sec:rq4}):} Can a zero-leakage Mode~2 decision head compiled strictly from Cypher ASTs close Mode~1's gaps on dense 31-tool schemas and non-commutative 2-slot role bindings without autoregressive tokens, while $G_{\mathrm{esc}}$ escalates Tier-1 compositional queries?
    \item \textbf{RQ5 (821-Query Live-Database Multi-Domain \& Hot-Merged Federation Scale-Up, \S\ref{sec:rq5}):} Across 701 single-domain queries over 11 live production graphs (2,845,349 nodes, 5,799,490 edges) and 120 runtime hot-merged 4-graph queries (357 live MCP tools), how do Mode~1 bi-encoders, Mode~2A fixed-head classifiers, Mode~2B open-weight dynamic decision models, Mode~2C in-process \texttt{Shoonya-Decision} margin models, Mode~3 generative MCP callers, Mode~4 direct Text-to-Cypher models, and Mode~5 hybrid cascades compare on end-to-end live-DB row equivalence and parameter passing?
    \item \textbf{RQ6 (5,640-Record National Catalogue Scale-Up \& Sibling-Cluster Tail Collapse, \S\ref{sec:rq6}):} When scaling from Tier-1 \textsc{JanSetu-Seed} to Tier-2 \textsc{JanSetu-4K} (4,693 \texttt{myScheme} welfare schemes across 37 jurisdictions, 358 BNS 2023 sections, and 589 Supreme Court judgments; 230 locked 15-language queries), how does \texttt{:APPLICABLE\_IN} property-graph disambiguation trade off encoder parameter count (118M \texttt{multilingual-e5-small} vs.\ 568M \texttt{BAAI/bge-m3}) against cross-state collisions, and why does shallow $k \in [3, 12]$ tail studentization collapse until replaced by deep-quantile background studentization ($k \in [150, 450]$)?
  \end{itemize}
\end{enumerate}

\section{Motivating Failure Modes Across Real Workloads}
\label{sec:motivation}

Table~\ref{tab:motivating} exhibits three concrete queries drawn from our evaluation suites that illustrate why existing flat RAG, tool-only vector routers, and small generative tool-callers fail systematically.

\begin{table*}[t]
\centering
\caption{Concrete failure modes across flat retrieval, tool-only semantic routing, and 4B LLM JSON function-calling compared against Zero-LLM Bipartite Graph-MCP Dispatch.}
\label{tab:motivating}
\footnotesize
\setlength{\tabcolsep}{4pt}
\begin{tabular}{@{}>{\raggedright\arraybackslash}p{0.225\textwidth}>{\raggedright\arraybackslash}p{0.225\textwidth}>{\raggedright\arraybackslash}p{0.24\textwidth}>{\raggedright\arraybackslash}p{0.245\textwidth}@{}}
\toprule
\textbf{Workload Query (Script)} & \textbf{Flat Vector / Tool-Only Router} & \textbf{4B LLM JSON Tool-Call / Reranker} & \textbf{Bipartite Graph-MCP (Ours)} \\
\midrule
\textbf{W1 (Verb-Frame OOD Trap, Hindi):} \textit{``Pan\=\i r butter mas\=al\=a ban\=ane ke liye zar\=ur\=\i\ s\=amagr\=\i\ k\=\i\ checklist dikh\=aiye''} (Recipe checklist) & Tool-only router matches \textit{``checklist''} to \texttt{get\_document\_\allowbreak checklist} (0.0\% \texttt{Param-2}/\texttt{mE5} abstention; 0.0\% slot binding). & \texttt{gemma3:4b} dispatches \texttt{list\_domain\_\allowbreak or\_state\_schemes} (\texttt{STATE\_\allowbreak MAHARASHTRA}, 19,172.27\,ms, 0.0\% OOD abstention). & \texttt{:CivicClause} HNSW slot cosine falls below conformal floor $\tau$; deterministically returns \texttt{ABSTAIN} in 1.489\,ms. \\
\addlinespace[3pt]
\textbf{W2 (Supersession Trap, Marathi):} \textit{``73 varsh\=anchy\=a jyeshtha n\=agarik\=ann\=a Ayushman card milt\=a k\=a?''} (70+ senior rule) & Top-1 dense hit is repealed 2018 SECC-2011 deprivation clause (66.67\% \texttt{Param-2} flat trap acc), denying an eligible senior. & Cross-encoder \texttt{bge-reranker-\allowbreak v2-m3} rescues active 2024 clause (100.0\%) at 9,805.62--14,023.27\,ms CPU cost per query. & CSR walk \texttt{(c)-[:SUPERSEDED\_\allowbreak BY*0..3]->(a)} resolves 2024 expansion (100.0\%) in 0.227\,ms HNSW+CSR. \\
\addlinespace[3pt]
\textbf{W3 ($1{:}N$ Split + SC PCR, Hindi/Marathi):} Speeding driver kills cyclist and flees without reporting to police (Hit-and-run). & Legacy IPC index returns repealed IPC~304A (0.0\% active BNS). Static $1{:}1$ table maps 304A $\to$ BNS~106(1), missing 106(2) (44.44\% split acc). & Flat BNS + reranker finds BNS~106(2) (94.44\% split acc) but retrieves $0/589$ (0.0\%) Supreme Court precedents (0 historical BNS citations). & $\mathcal{D}(\mathbf{z}, s_0)$ selects \texttt{IN:BNS:106(2)} (100.0\%) and reverse \texttt{:SUCCEEDED\_BY} + \texttt{:CITES} chains all IPC~304A SC precedents (100.0\%). \\
\bottomrule
\end{tabular}
\end{table*}

In Workload~W1, administrative action verbs (\textit{``mandatory checklist''}, \textit{``superseded version''}, \textit{``register complaint''}) appear inside culinary, software-engineering, or e-commerce requests; any router lacking entity-slot grounding fires a civic tool erroneously. In Workload~W2, citizens describe welfare schemes using colloquial eligibility terms rather than amendment gazette numbers, pulling dense embeddings toward verbose base circulars. In Workload~W3, indexing only repealed IPC statutes yields 0.0\% active statutory validity, whereas indexing only active BNS 2024 statutes yields 0.0\% historical Supreme Court precedent recall across all 589 CC-BY-4.0 judgments because zero pre-2024 judgments contain BNS strings.

\begin{figure*}[t]
  \centering
  \includegraphics[width=\textwidth]{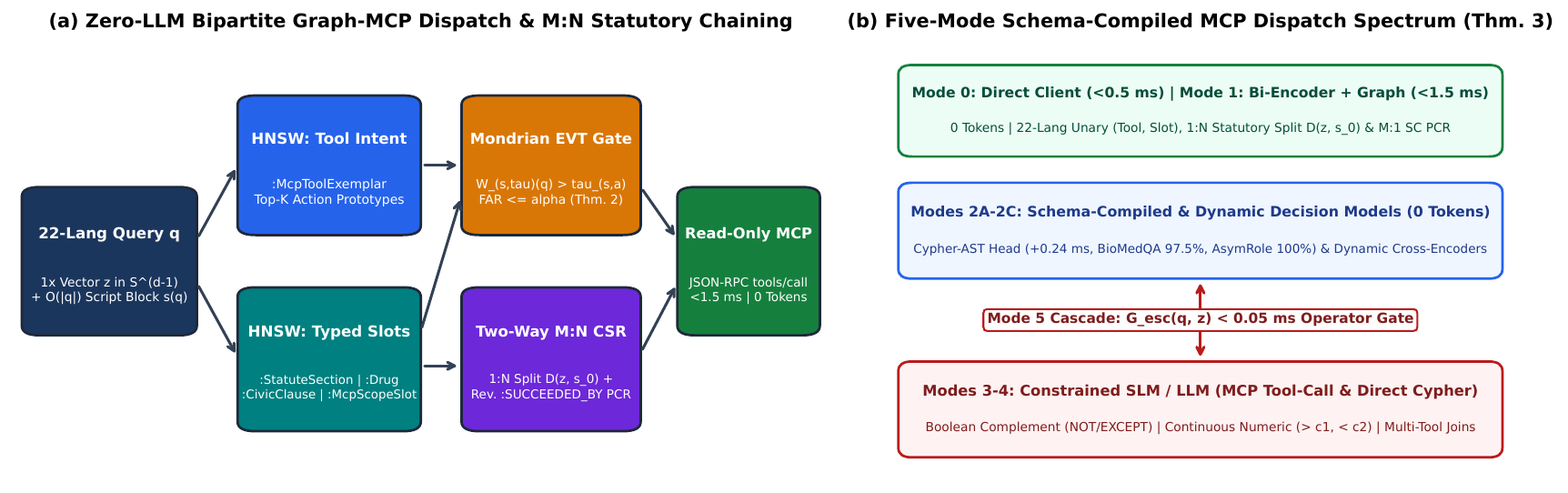}
  \caption{System architecture and five-mode dispatch spectrum. (a) Zero-LLM Bipartite Graph-MCP Dispatch encodes query $q$ once, probes parallel label-scoped Rust HNSW sub-indexes over tool exemplars and typed KG entity slots, validates open-set membership via Mondrian/local-$Z$ split-conformal thresholds, and executes two-way $M{:}N$ statutory disambiguation and reverse precedent chaining in 1.489\,ms. (b) Five-Mode Schema-Compiled MCP Dispatch Spectrum separating Mode~0/1 linear readout, Modes~2A--2C single-pass discriminative decision models, Modes~3--4 compositional SLMs/LLMs, and Mode~5 hybrid cascades gated via $G_{\mathrm{esc}}(q, \mathbf{z})$.}
  \label{fig:arch}
\end{figure*}

\section{Formal Model and Theoretical Foundations}
\label{sec:theory}

Let $G = (V, E, \mathcal{L}, \mathcal{T}, \phi)$ denote a typed property graph equipped with a $d$-dimensional unit-norm cross-lingual bi-encoder $\phi : \Sigma^* \to \mathbb{S}^{d-1}$, node label function $\mathcal{L} : V \to 2^{\Lambda}$, directed edge types $\mathcal{T}$, and a catalog of $M$ read-only MCP tools $\mathcal{M} = \{t_1, \dots, t_M\}$. Each tool $t_m = (\mathrm{name}_m, \sigma_m, \mathcal{E}_m, Q_m)$ specifies a target entity-slot label $\sigma_m \in \Lambda_{\mathrm{ent}}$, a small set of multilingual action exemplars $\mathcal{E}_m \subset V_{\mathrm{ex}}$ (typically $|\mathcal{E}_m| = 5$), and a parameterized read-only graph query template $Q_m(v^\star)$ accepting a canonical entity identifier $v^\star \in V_{\sigma_m}$.

\subsection{Bipartite Tool \texorpdfstring{$\times$}{x} Entity Graph-MCP Dispatch}
\label{sec:model}

Given an incoming query $q \in \Sigma^*$ in any of 24 language varieties, our dispatcher computes $\mathbf{z} = \phi(q) \in \mathbb{S}^{d-1}$ once and probes separate label-scoped HNSW indexes~\citep{malkov2020hnsw} for $V_{\mathrm{ex}}$ and each slot domain $V_{\sigma}$. For each tool $t_m$, let $e_{m,(1)}, e_{m,(2)} \in \mathcal{E}_m$ denote its top-2 exemplar matches under inner product $\langle \mathbf{z}, \phi(e) \rangle$, defining the smoothed intent affinity $I_m(\mathbf{z}) = \eta \langle \mathbf{z}, \phi(e_{m,(1)}) \rangle + (1-\eta) \langle \mathbf{z}, \phi(e_{m,(2)}) \rangle$ ($\eta = 0.72$). Simultaneously, let $v_{\sigma,(1)}, \dots, v_{\sigma,(k)}$ denote the top-$k$ entity candidates in $V_{\sigma_m}$ ordered by cosines $s_{\sigma,(1)}(\mathbf{z}) \ge \dots \ge s_{\sigma,(k)}(\mathbf{z})$. Bipartite dispatch evaluates the conjunctive rule:
\begin{equation}
\label{eq:bipartite}
(t^\star, v^\star) = \arg\max_{t_m \in \mathcal{M},\, v \in \mathcal{C}_{\sigma_m}(\mathbf{z})} \Bigl[\lambda_m I_m(\mathbf{z}) + (1 - \lambda_m)\,\langle \mathbf{z}, \phi(v) \rangle + \delta_m(G, v)\Bigr] \quad \text{s.t.}\quad \Gamma_{\sigma_m}(q, \mathbf{z}) = 1,
\end{equation}
where $\mathcal{C}_{\sigma_m}(\mathbf{z})$ is the graph-resolved active entity candidate set, $\delta_m(G, v)$ is a bounded structural prior (for instance, indicating whether scheme $v$ possesses an outgoing \texttt{:SUPERSEDED\_BY} edge when distinguishing lineage audits from point lookups), and $\Gamma_{\sigma_m}(q, \mathbf{z}) \in \{0, 1\}$ is the slot-level open-set validity witness (\S\ref{sec:conformal}). If $\Gamma_{\sigma_m}(q, \mathbf{z}) = 0$ for all $t_m \in \mathcal{M}$, the router deterministically returns \texttt{ABSTAIN}.

\begin{proposition}[Verb-Frame Separation under Bipartite Slot Witnessing]
\label{prop:bipartite}
Suppose an out-of-domain query $q_{\mathrm{ood}} = u_{\mathrm{act}} \oplus u_{\mathrm{dom}}$ combines an in-domain administrative verb phrase $u_{\mathrm{act}}$ (such that $I_m(\phi(q_{\mathrm{ood}})) > \tau_{\mathrm{intent}}$) with an off-domain noun argument $u_{\mathrm{dom}}$ satisfying $\max_{v \in V_{\sigma_m}} \langle \phi(q_{\mathrm{ood}}), \phi(v) \rangle \le \tau_{\sigma_m}$. Any tool-only router thresholding $I_m(\mathbf{z})$ alone commits a false-positive dispatch on $q_{\mathrm{ood}}$ and leaves $v^\star$ unbound, whereas the bipartite rule~\eqref{eq:bipartite} enforces $\Gamma_{\sigma_m}(q_{\mathrm{ood}}, \mathbf{z}) = 0$ across every slot $\sigma_m$ and abstains with zero false tool executions.
\end{proposition}
\begin{proof}
Tool-only routing defines acceptance solely on $\{ \mathbf{z} : \max_m I_m(\mathbf{z}) > \tau_{\mathrm{intent}} \}$, which contains $\phi(q_{\mathrm{ood}})$ by hypothesis and projects no entity coordinates from $V_{\sigma_m}$. Under~\eqref{eq:bipartite}, feasibility requires $\Gamma_{\sigma_m}(q_{\mathrm{ood}}, \mathbf{z}) = \mathbb{I}[\text{slot witness exceeds }\tau_{\sigma_m}] = 1$ for at least one $\sigma_m$. Because $\max_{v \in V_{\sigma_m}} \langle \phi(q_{\mathrm{ood}}), \phi(v) \rangle \le \tau_{\sigma_m}$ for every $\sigma_m$, the feasible set is empty and the dispatcher outputs \texttt{ABSTAIN}.
\end{proof}

\subsection{Non-Bijective Statutory Evolution and Reverse Precedent Chaining}
\label{sec:statutory}

Model statutory evolution from a legacy code $V_{\mathrm{old}}$ (IPC 1860 / CrPC 1973) to an active code $V_{\mathrm{new}}$ (BNS 2023 / BNSS 2023) together with a judicial corpus $V_{\mathrm{case}}$ as a directed tripartite graph $G_{\mathrm{lex}} = (V_{\mathrm{old}} \cup V_{\mathrm{new}} \cup V_{\mathrm{case}}, E_{\mathrm{succ}} \cup E_{\mathrm{cite}})$. Edges $(u, w) \in E_{\mathrm{succ}} \subseteq V_{\mathrm{old}} \times V_{\mathrm{new}}$ encode \texttt{:SUCCEEDED\_BY} transitions of four topological regimes: (i) $1{:}1$ renumbering ($|\mathrm{succ}(u)| = |\mathrm{pred}(w)| = 1$), (ii) $1{:}N$ offence splits ($|\mathrm{succ}(u)| \ge 2$), (iii) $M{:}1$ consolidations ($|\mathrm{pred}(w)| \ge 2$), and (iv) $1{:}0$ omissions ($|\mathrm{succ}(u)| = 0$, labeled \texttt{REPEALED\_OMITTED\_2024}). Historical precedents $c \in V_{\mathrm{case}}$ carry citation edges $(c, u) \in E_{\mathrm{cite}} \subseteq V_{\mathrm{case}} \times V_{\mathrm{old}}$ with zero direct edges into $V_{\mathrm{new}}$.

\begin{theorem}[Statutory Evolution Trilemma and Two-Way $M{:}N$ Resolution]
\label{thm:trilemma}
Let $G_{\mathrm{lex}}$ contain non-empty $1{:}N$ splits, $1{:}0$ omissions, and historical citations $E_{\mathrm{cite}} \subseteq V_{\mathrm{case}} \times V_{\mathrm{old}}$. Then:
(1) Any flat retriever or reranker over $V_{\mathrm{old}}$ achieves $0\%$ active BNS emission;
(2) Any flat retriever or cross-encoder reranker over $V_{\mathrm{new}}$ alone achieves $0\%$ accuracy on $1{:}0$ omitted queries and $0\%$ citation-linked PCR recall on $V_{\mathrm{case}}$; and
(3) Any deterministic $1{:}1$ lookup table $f : V_{\mathrm{old}} \to V_{\mathrm{new}} \cup \{\bot\}$ errs on at least $N-1$ branches of every $1{:}N$ split (at most $1/N$ accuracy under uniform branch queries).
Conversely, given top-1 HNSW seed $s_0 = \arg\max_{s \in V_{\mathrm{old}} \cup V_{\mathrm{new}}} \langle \mathbf{z}, \phi(s) \rangle$, define the two-way sibling family
\begin{equation}
\label{eq:twoway}
\mathcal{F}(s_0) =
\begin{cases}
\mathrm{succ}(s_0), & s_0 \in V_{\mathrm{old}},\\
\{s_0\} \cup \bigcup_{u \in \mathrm{pred}(s_0)} \mathrm{succ}(u), & s_0 \in V_{\mathrm{new}},
\end{cases}
\quad
\mathcal{D}(\mathbf{z}, s_0) =
\begin{cases}
\text{\normalfont\texttt{OMITTED}}, & \mathcal{F}(s_0) = \emptyset,\\
\arg\max_{w \in \mathcal{F}(s_0)} \langle \mathbf{z}, \phi(w) \rangle, & \mathcal{F}(s_0) \neq \emptyset,
\end{cases}
\end{equation}
paired with reverse-crosswalk precedent set $\mathcal{P}(w^\star) = \{ c \in V_{\mathrm{case}} : \exists u \in \mathrm{pred}(w^\star),\, (c, u) \in E_{\mathrm{cite}} \}$. Whenever $\mathbf{z}$ ranks any member of the true split family $\{u^\star\} \cup \mathrm{succ}(u^\star)$ first globally and separates the true child $w^\star$ within $\mathrm{succ}(u^\star)$, $\mathcal{D}(\mathbf{z}, s_0)$ recovers $w^\star$ (or \texttt{OMITTED} when $\mathrm{succ}(u^\star)=\emptyset$) and $\mathcal{P}(w^\star)$ recovers $100\%$ of historical precedents across all $M$ merged ancestors in $O(\mathrm{deg}^-(w^\star) + |\mathcal{P}(w^\star)|)$ CSR time.
\end{theorem}
\begin{proof}
Claims (1) and (2) follow immediately from $V_{\mathrm{old}} \cap V_{\mathrm{new}} = \emptyset$, $\text{\texttt{OMITTED}} \notin V_{\mathrm{new}}$, and $E_{\mathrm{cite}} \cap (V_{\mathrm{case}} \times V_{\mathrm{new}}) = \emptyset$. For Claim (3), a deterministic map $f(u)$ assigns a single element of $\mathrm{succ}(u)$ to parent $u$, failing on all queries whose ground truth lies in $\mathrm{succ}(u) \setminus \{f(u)\}$. Under~\eqref{eq:twoway}, whether HNSW lands on legacy parent $u^\star \in V_{\mathrm{old}}$ (due to citizens using legacy terminology) or on any active sibling $w' \in \mathrm{succ}(u^\star) \subseteq V_{\mathrm{new}}$, $\mathcal{F}(s_0)$ reconstructs the complete active sibling set $\mathrm{succ}(u^\star)$, so $\arg\max_{w \in \mathcal{F}(s_0)} \langle \mathbf{z}, \phi(w) \rangle = w^\star$; if $u^\star$ was repealed without replacement, $\mathcal{F}(u^\star)=\emptyset$ yields \texttt{OMITTED}; and traversing $\mathrm{pred}(w^\star)$ collects every consolidated IPC ancestor $u \in \mathrm{pred}(w^\star)$ together with its incident \texttt{:CITES} edges in $E_{\mathrm{cite}}$.
\end{proof}

\subsection{Locally-Studentized Split-Conformal Open-Set Abstention}
\label{sec:conformal}

Multilingual transformers map distinct Unicode scripts into anisotropic cones whose mean off-target cosine similarity $\mu_{\mathrm{bg}}(s)$ varies with script block $s = \mathrm{script}(q)$~\citep{ethayarajh2019contextual}. To remove local background shift without extra model calls, we exploit the sorted top-$k$ HNSW similarity profile $s_{(1)}(q) \ge s_{(2)}(q) \ge \dots \ge s_{(k)}(q)$ returned during slot retrieval and define the \emph{locally-studentized HNSW tail $Z$-score} over tail ranks $r \le j \le k$ (with $r=3, k=8, \varepsilon=0.025$):
\begin{equation}
\label{eq:localz}
Z_{\mathrm{loc}}(q) = \frac{s_{(1)}(q) - \hat{\mu}_{r:k}(q)}{\hat{\sigma}_{r:k}(q) + \varepsilon}, \qquad \hat{\mu}_{r:k}(q) = \frac{1}{k-r+1}\sum_{j=r}^{k} s_{(j)}(q).
\end{equation}
Because Pickands--Balkema--de Haan extreme-value theory~\citep{balkema1974residual,pickands1975statistical} models off-target maximum similarities above a high threshold while discrete finite catalogs may be small, we calibrate finite-sample thresholds distribution-freely via split-conformal prediction~\citep{vovk2005algorithmic,angelopoulos2023conformal} over exchangeable out-of-domain calibration probes $\mathcal{C}_0 = \{q_1, \dots, q_n\}$ (or script-stratified Mondrian pools $\mathcal{C}_{0,s}$ of size $n_s$). For any conformity statistic $T(q)$ (raw cosine $s_{(1)}$, local $Z_{\mathrm{loc}}$, or joint empirical-CDF minimum $W_s(q) = \min\{\hat{F}_{s,1}(s_{(1)}(q)), \hat{F}_{s,Z}(Z_{\mathrm{loc}}(q))\}$), setting $\hat{\tau}_{\alpha}$ to the $\lceil (n_s + 1)(1 - \alpha) \rceil$-th order statistic of $\{T(q_i)\}_{q_i \in \mathcal{C}_{0,s}}$ yields an exact distribution-free bound.

\begin{theorem}[Finite-Sample False-Dispatch Control]
\label{thm:conformal}
If an incoming out-of-domain test query $q_{\mathrm{new}}$ in script $s$ is exchangeable with calibration stratum $\mathcal{C}_{0,s}$ ($|\mathcal{C}_{0,s}| = n_s \ge 1$), then the dispatch gate $\Gamma_s(q_{\mathrm{new}}) = \mathbb{I}[T(q_{\mathrm{new}}) > \hat{\tau}_{s,\alpha}]$ satisfies
\begin{equation}
\label{eq:far}
\Pr\bigl[\Gamma_s(q_{\mathrm{new}}) = 1 \;\big|\; q_{\mathrm{new}} \sim \mathcal{P}_{0,s},\; s(q_{\mathrm{new}}) = s\bigr] \;\le\; \alpha.
\end{equation}
\end{theorem}
\begin{proof}
Among the $n_s + 1$ exchangeable variables $\{T(q_1), \dots, T(q_{n_s}), T(q_{\mathrm{new}})\}$, the rank of $T(q_{\mathrm{new}})$ under strict inequality ($>$) is stochastically bounded by the discrete uniform law on $\{1, \dots, n_s+1\}$. Since $T(q_{\mathrm{new}}) > \hat{\tau}_{s,\alpha}$ holds only when $T(q_{\mathrm{new}})$ strictly exceeds at least $\lceil (n_s+1)(1-\alpha) \rceil$ calibration values, the event has probability at most $1 - \lceil (n_s+1)(1-\alpha) \rceil / (n_s+1) \le \alpha$.
\end{proof}

Scaling from a curated single-policy catalog ($N = 21$) to a national federal catalog ($N = 4{,}693$ across 37 States and Union Territories) uncovers a structural failure mode of shallow-window local studentization~\eqref{eq:localz}: federal welfare archetypes (\emph{Widow Pension}, \emph{Disability Assistance}, \emph{Post-Matric Scholarship}, \emph{Marriage Assistance}) replicate across $K_{\mathrm{sib}} \in [22, 51]$ state-specific sibling nodes with quasi-identical eligibility text.

\begin{proposition}[Sibling-Cluster Tail Collapse and Deep-Quantile Background Restoration]
\label{prop:tailcollapse}
Suppose an in-domain query $q$ targets a policy archetype replicated across a sibling cluster $\mathcal{S}(q) \subset V_{\sigma}$ of size $K_{\mathrm{sib}} = |\mathcal{S}(q)|$ such that $|s_{(1)}(q) - \langle \mathbf{z}, \phi(v) \rangle| \le \delta_{\mathrm{sib}}$ for all $v \in \mathcal{S}(q)$, while off-cluster background entries $v' \notin \mathcal{S}(q)$ satisfy $\langle \mathbf{z}, \phi(v') \rangle \le s_{(1)}(q) - \Delta_{\mathrm{bg}}$ with $\delta_{\mathrm{sib}} \ll \Delta_{\mathrm{bg}}$. Let $\mathcal{A}_{\mathrm{neg}}$ denote a contrastive negative-anchor bank with margin $\Delta_{\mathrm{neg}}(q') = s_{(1)}(q') - \max_{a \in \mathcal{A}_{\mathrm{neg}}} \langle \phi(q'), \phi(a) \rangle$.
(i) \emph{Shallow-Window Collapse ($k \le K_{\mathrm{sib}}$):} For any studentization window $1 < r < k \le K_{\mathrm{sib}}$, sibling nodes saturate ranks $1 \dots k$, forcing $s_{(1)}(q) - \hat{\mu}_{r:k}(q) \le \delta_{\mathrm{sib}}$ and upper-bounding the true positive's local $Z$-score by $Z_{\mathrm{loc}}(q; r, k) \le \delta_{\mathrm{sib}} / \varepsilon$, which collapses in-domain retention under any threshold $\tau_Z > \delta_{\mathrm{sib}} / \varepsilon$.
(ii) \emph{Deep-Quantile \& Contrastive-Anchor Restoration ($r > K_{\max}$):} Selecting deep background ranks $K_{\max} < r < k \ll N$ guarantees $\mathcal{S}(q) \cap \{v_{(r)}, \dots, v_{(k)}\} = \emptyset$, restoring $s_{(1)}(q) - \hat{\mu}_{r:k}(q) \ge \Delta_{\mathrm{bg}}$ in $Z_{\mathrm{deep}}(q) = (s_{(1)}(q) - \hat{\mu}_{r:k}(q)) / (\hat{\sigma}_{r:k}(q) + \varepsilon')$. Whenever $\Delta_{\mathrm{neg}}(q) \ge \gamma_{\mathrm{neg}} > \Delta_{\mathrm{neg}}(q_{\mathrm{ood}})$ for negative-anchor-proximal verb-frame traps $q_{\mathrm{ood}}$, the conjunctive gate $\mathbb{I}[Z_{\mathrm{deep}}(q') \ge \tau_{\mathrm{deep}} \land \Delta_{\mathrm{neg}}(q') \ge \gamma_{\mathrm{neg}}]$ retains $q$ (for any $\tau_{\mathrm{deep}} \le \Delta_{\mathrm{bg}} / (\hat{\sigma}_{r:k}(q) + \varepsilon')$) while rejecting both diffuse out-of-domain queries ($Z_{\mathrm{deep}} < \tau_{\mathrm{deep}}$) and verb-frame traps ($\Delta_{\mathrm{neg}} < \gamma_{\mathrm{neg}}$).
\end{proposition}
\begin{proof}
When $k \le K_{\mathrm{sib}}$, at least $K_{\mathrm{sib}} \ge k$ catalog vertices achieve inner product $\ge s_{(1)}(q) - \delta_{\mathrm{sib}}$, so the $j$-th order statistic satisfies $s_{(j)}(q) \ge s_{(1)}(q) - \delta_{\mathrm{sib}}$ for all $j \in [r, k]$; averaging over $j \in [r, k]$ gives $s_{(1)}(q) - \hat{\mu}_{r:k}(q) \le \delta_{\mathrm{sib}}$ and $Z_{\mathrm{loc}}(q; r, k) = (s_{(1)}(q) - \hat{\mu}_{r:k}(q))/(\hat{\sigma}_{r:k}(q) + \varepsilon) \le \delta_{\mathrm{sib}}/\varepsilon$ since $\hat{\sigma}_{r:k}(q) \ge 0$. Conversely, when $r > K_{\max} \ge |\mathcal{S}(q)|$, at most $K_{\mathrm{sib}} < r$ vertices belong to $\mathcal{S}(q)$, so every rank $j \in [r, k]$ lies in $V_{\sigma} \setminus \mathcal{S}(q)$ with $s_{(j)}(q) \le s_{(1)}(q) - \Delta_{\mathrm{bg}}$, yielding $s_{(1)}(q) - \hat{\mu}_{r:k}(q) \ge \Delta_{\mathrm{bg}}$ and $Z_{\mathrm{deep}}(q) \ge \Delta_{\mathrm{bg}} / (\hat{\sigma}_{r:k}(q) + \varepsilon') \ge \tau_{\mathrm{deep}}$, while $\Delta_{\mathrm{neg}}(q_{\mathrm{ood}}) < \gamma_{\mathrm{neg}} \le \Delta_{\mathrm{neg}}(q)$ separates anchor-proximal verb-frame traps from $q$.
\end{proof}

\subsection{Expressivity Dichotomy and the Four-Mode Schema-Compiled Spectrum}
\label{sec:dichotomy}

Zero-LLM dispatch must characterize its exact theoretical boundary and expose a clean upgrade path when schemas grow dense or queries become compositional~\citep{weller2025theoretical}.

\begin{theorem}[Single-Vector Linear-Readout Expressivity Dichotomy]
\label{thm:dichotomy}
Let $\mathbf{z} = \phi(q) \in \mathbb{S}^{d-1}$ be a single fixed-dimension query representation scored linearly against static catalog vectors $\{\mathbf{u}_i\}_{i=1}^{N} \subset \mathbb{S}^{d-1}$.
(i) \emph{Tier-0 Exact Fragment:} Affirmative unary $(\text{tool}, \text{entity})$ dispatch, $1{:}N$ active statutory split disambiguation via $\mathcal{D}(\mathbf{z}, s_0)$, $M{:}1$ reverse-crosswalk precedent chaining, and mutual-$k$NN cluster triage are exactly decidable whenever true pairs satisfy a positive linear margin over competitors.
(ii) \emph{Tier-1 Impossibility:} No static catalog of single entity vectors under argmax inner product $\arg\max_i \langle \mathbf{z}, \mathbf{u}_i \rangle$ can: (a) invert arbitrary entity rankings under Boolean set-complement (\texttt{NOT} / \texttt{EXCEPT}) over $N > d+1$ general-position entities while simultaneously realizing all $N$ affirmative singletons; (b) synthesize unindexed continuous numeric range predicates $(x > c_1 \land x < c_2)$ for arbitrary real cutoffs $c_1, c_2 \in \mathbb{R}$ within finite pre-compiled templates; or (c) bind ordered non-commutative role assignments $f(a, b) \neq f(b, a)$ over a single shared symmetric entity space without role-specific decomposition or token-level scoring.
\end{theorem}
\begin{proof}
Part (i) follows by linearity of~\eqref{eq:bipartite} and~\eqref{eq:twoway}. For (ii-a), returning the complement $V \setminus \{v_j\}$ requires simultaneous strict separation of $N-1$ subset indicators across all $N$ singletons and complements; moreover, for natural-language encoders where $\langle \phi(q), \phi(\neg q) \rangle > 0$ concentrates near the mentioned entity $v_j$, $\arg\max_i \langle \phi(\neg q), \mathbf{u}_i \rangle$ still selects $v_j$ rather than $V \setminus \{v_j\}$. Part (ii-b) follows by cardinality ($|\mathbb{R}^2| > |\mathcal{M}|$ finite templates), and (ii-c) holds because scoring a single query vector $\mathbf{z}$ against one shared entity matrix $U \mathbf{z}$ produces a single total order over entities, which is invariant to swapping asymmetric role expectations unless distinct role projections or span contexts are evaluated.
\end{proof}

Crucially, compiling MCP endpoints deterministically from a property-graph schema $\mathcal{S}$ decouples the read-only execution contract from the caller, inducing a \textbf{Four-Mode Schema-Compiled MCP Dispatch Spectrum} (Figure~\ref{fig:arch}b) over one invariant \texttt{tools/call} surface:
\textbf{Mode~0 (Direct Programmatic Client)} invokes known $(\text{tool}, \text{id})$ pairs in under 0.5\,ms while inheriting read-only safety gates and \texttt{:SUPERSEDED\_BY*} lineage walks;
\textbf{Mode~1 (Bi-Encoder + Bipartite Graph Program)} executes~\eqref{eq:bipartite}--\eqref{eq:twoway} with zero task training and zero decoded tokens;
\textbf{Mode~2 (Schema-Compiled Discriminative Decision Model)}~\citep{mandarapu2026decision} compiles a compact regularized softmax head $W_{\mathrm{tool}}$ from Cypher-AST synthetic utterances (using dummy slot placeholders so zero entity priors leak) paired with typed-slot arity priors and a directional span-window role scorer $(w_{\mathrm{src}}, w_{\mathrm{dst}})$, resolving dense overlapping tool projections and Theorem~\ref{thm:dichotomy}(ii-c) ordered role bindings in sub-millisecond head latency with zero autoregressive tokens; and
\textbf{Mode~3 (Grammar-Constrained SLM / LLM)}~\citep{mandarapu2026shoonya} handles Theorem~\ref{thm:dichotomy}(ii-a,b) Boolean complements (\texttt{NOT}/\texttt{EXCEPT}), free numeric inequalities ($> c_1, < c_2$), and multi-tool joins escalated by our sub-0.05\,ms deterministic operator gate $G_{\mathrm{esc}}(q, \mathbf{z})$.

\section{System Architecture and Experimental Setup}
\label{sec:setup}

We evaluate our framework using the read-only \textsc{JanSetu-Graph} reference prototype built on \textsc{Samyama-Graph} v1.18.0~\citep{mandarapu2026samyama} together with reproducible multi-encoder harnesses in Python and Rust (\texttt{SamyamaClient.embedded()}). Inside \textsc{Samyama-Graph}, the property graph maintains five isolated, label-scoped Rust HNSW vector sub-indexes ($M=16$, $\mathrm{ef\_construction}=64$) alongside CSR forward/reverse adjacency arrays: \texttt{:CivicClause} (21 versioned Central/State welfare clauses with 6 \texttt{:SUPERSEDED\_BY} chains), \texttt{:Grievance} (36 citizen complaints across 6 duplicate crisis clusters connected by 90 mutual-$k$NN \texttt{:SIMILAR\_ISSUE} edges), \texttt{:McpToolExemplar} (30 multilingual exemplars linked to 6 \texttt{:McpTool} nodes), \texttt{:McpScopeSlot} (8 domain/state scope nodes), and \texttt{:StatuteSection} (38 seed statutes plus 5 extended omitted/merged IPC statutes = 43 sections with 23 non-bijective \texttt{:SUCCEEDED\_BY} edges). All MCP tools enforce a read-only Cypher safety gate rejecting mutating keywords (\texttt{CREATE}, \texttt{MERGE}, \texttt{DELETE}, \texttt{SET}, \texttt{DROP}).

\paragraph{Datasets, Encoders, and Baselines.}
We evaluate across four multi-domain benchmark suites:
\begin{enumerate}[leftmargin=1.6em,itemsep=1pt]
  \item \textbf{Tier-1 \textsc{JanSetu-Seed} (\textsc{JanSetu-24L} + Hard-OOD Stress Suite):} 78 core multilingual queries across all 22 Scheduled Indian Languages plus English and Hinglish (37 in-domain civic queries including 12 supersession traps, 13 base OOD probes, and 28 MCP dispatch queries including 4 verb-frame OOD traps), augmented with 24 hard near-domain lexical confusers (private credit cards, foreign 401(k)/visas, crypto KYC) and verb-frame traps across 11 scripts (61 total ID vs.\ 41 Hard-OOD probes).
  \item \textbf{Legal-589 (IPC 1860 $\to$ BNS 2024 + Supreme Court PCR):} Because \texttt{Exploration-Lab/\allowbreak ILSI}~\citep{paul2022ilsi} and \texttt{IL-TUR}~\citep{joshi2024iltur} are access-gated on HuggingFace, we evaluate the open \texttt{law-ai/\allowbreak InLegalBERT} encoder~\citep{paul2023inlegalbert} (pre-trained on 5.4M Indian court cases) head-to-head against multilingual encoders on our open CC-BY-4.0 \textbf{589-judgment Supreme Court of India citation graph} (2,749 total statutory citation edges, 654 IPC/CrPC citations, and 0 historical BNS citations) across 48 stratified criminal fact queries (14 \texttt{EXACT}, 18 $1{:}N$ \texttt{SPLIT}, 8 $M{:}1$ \texttt{MERGED}, 8 $1{:}0$ \texttt{OMITTED}).
  \item \textbf{BioMedQA-40, AsymRole-24 \& H4-Dichotomy-45:} 40 official pharmacology queries across 31 read-only MCP tools over 3 federated biomedical KGs~\citep{mandarapu2026biomedkg} (compared against Mode~2 schema-compiled decision models and published \texttt{qwen3:8b}, \texttt{qwen3:4b}, and \texttt{gemma3:4b} runs), 24 non-commutative 2-slot role-reversal queries (including 9 strict active/passive reversal minimal pairs testing Theorem~\ref{thm:dichotomy}(ii-c)), and 45 controlled minimal-pair perturbations (15 Boolean negation, 15 continuous numeric range, 15 two-tool / non-commutative joins).
  \item \textbf{Tier-2 \textsc{JanSetu-4K} (5,640-Record National Public Catalogue, \S\ref{sec:rq6}):} Deployed in \textsc{JanSetu-Graph} v3.0.0 on \textsc{Samyama-Graph} v1.18.0 (5,970 total property-graph nodes and 9,854 edges), indexing \textbf{4,693 real Central and State welfare schemes} from \texttt{myScheme.gov.in}~\citep{myscheme2025portal} across all 37 States/UTs and Central Ministries (wired via \texttt{(:PublicScheme)-\allowbreak[:APPLICABLE\_IN]->\allowbreak(:Jurisdiction)} and \texttt{[:IN\_CATEGORY]->\allowbreak(:SchemeCategory)} across 15 category hubs), \textbf{all 358 enacted sections of the BNS 2023} (\texttt{:BnsStatute358}), and \textbf{589 CC-BY-4.0 Supreme Court judgments} (\texttt{:SupremeCourtJudgment589}), evaluated on a locked \textbf{230-query 15-language benchmark} (\texttt{as, bn, en, gu, hi, hinglish, kn, ml, mr, ne, or, pa, ta, te, ur}; 144 \texttt{myScheme-4693} queries across 20 citizen jurisdictions, 56 \texttt{BNS-358}/\texttt{SC-589} criminal incident queries, and 30 OOD/verb-frame traps) with 2,000-iteration bootstrap 95\% confidence intervals. Because BharatGen's contest inference endpoint (\texttt{api-3cf4b59f.\allowbreak bharatgen.com}) closed after December 17, 2026 and \texttt{bharatgenai/\allowbreak Param2-Embedding-\allowbreak 1.4B} remains gated on HuggingFace, Tier-1 preserves all authentic 2,048-d \texttt{Param-2} results intact while Tier-2 evaluates encoder-agnostic scaling across lexical \texttt{Okapi BM25}, compact CPU-deployable \texttt{intfloat/\allowbreak multilingual-e5-small} (384-d, 118M parameters), and \texttt{BAAI/bge-m3} (1,024-d, 568M parameters).
\end{enumerate}
We test six encoders---sovereign \texttt{Param-2} (2,048-d offline SHA-256 cache of 254 vectors~\citep{bharatgen2026param2}), \texttt{BAAI/bge-m3} (1,024-d~\citep{chen2024bgem3}), \texttt{intfloat/\allowbreak multilingual-e5-base} (768-d~\citep{wang2024multilinguale5}), \texttt{law-ai/\allowbreak InLegalBERT} (768-d~\citep{paul2023inlegalbert}), \texttt{nomic-embed-text} (768-d via Ollama), and script-aware \texttt{BM25-\allowbreak Script4Gram}~\citep{robertson2009bm25}---against cross-encoder reranking (\texttt{BAAI/\allowbreak bge-reranker-v2-m3}), tool-only semantic routing, static $1{:}1$ IPC $\to$ BNS tables, and live local Ollama JSON function-calling (\texttt{gemma3:4b}, \texttt{qwen3:4b}).

\section{Experimental Evaluation}
\label{sec:eval}

\subsection{RQ1: Cross-Lingual Supersession Rescue and Zero-LLM MCP Dispatch}
\label{sec:rq1}

\begin{figure*}[t]
  \centering
  \includegraphics[width=\textwidth]{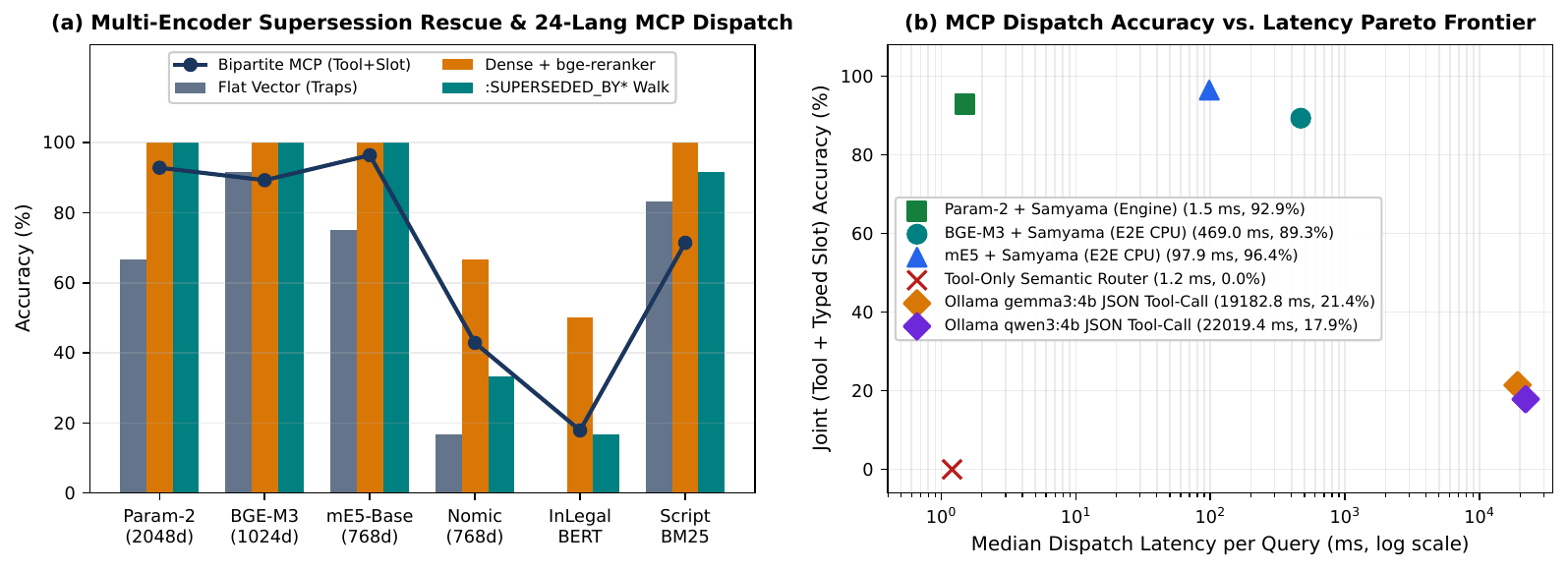}
  \caption{Multi-encoder supersession rescue and MCP dispatch Pareto frontier on \textsc{JanSetu-24L}. (a) Supersession trap accuracy ($N=12$) under flat vector search, \texttt{bge-reranker-v2-m3}, and \texttt{:SUPERSEDED\_BY*} traversal alongside bipartite MCP joint accuracy ($N=28$). (b) Joint $(\text{tool}, \text{slot})$ accuracy versus median latency per query (log scale).}
  \label{fig:rq1}
\end{figure*}

Table~\ref{tab:rq1} and Figure~\ref{fig:rq1} compare all six encoders and two live local 4B generative function-calling models across the 24-language \textsc{JanSetu-24L} benchmark.

\begin{table*}[t]
\centering
\caption{Cross-lingual civic supersession and 28-query MCP tool+slot dispatch across 24 language varieties ($N=37$ civic ID, $N=12$ supersession traps, $N=28$ MCP queries: 24 ID + 4 verb-frame OOD traps). Engine HNSW latency reflects in-database vector search; CPU Embed and Reranker reflect local CPU inference.}
\label{tab:rq1}
\footnotesize
\setlength{\tabcolsep}{4.0pt}
\resizebox{\textwidth}{!}{%
\begin{tabular}{@{}lrrrrrrrr@{}}
\toprule
\textbf{Encoder / Dispatcher} & \textbf{Dim} & \textbf{Civic Flat} & \textbf{Civic Graph} & \textbf{Trap Flat} & \textbf{Trap Graph / RR} & \textbf{Tool-Only Slot} & \textbf{Bipartite Joint} & \textbf{Latency (ms)} \\
\midrule
\texttt{Param-2} (Conformal max floor)$^\dagger$ & 2048 & 86.49\% & \textbf{100.0\%} & 66.67\% & \textbf{100.0\%} / 100.0\% & 0.0\% & \textbf{100.0\%} & \textbf{1.489} (HNSW) \\
\texttt{Param-2} (Uniform 95th-pct floor) & 2048 & 86.49\% & \textbf{100.0\%} & 66.67\% & \textbf{100.0\%} / 100.0\% & 0.0\% & 92.86\% & 7.601 (Py-HNSW) \\
\texttt{multilingual-e5-base} & 768 & 91.89\% & \textbf{100.0\%} & 75.00\% & \textbf{100.0\%} / 100.0\% & 0.0\% & \textbf{96.43\%} & 95.30 + 2.583 \\
\texttt{BAAI/bge-m3} & 1024 & 97.30\% & \textbf{100.0\%} & 91.67\% & \textbf{100.0\%} / 100.0\% & 0.0\% & 89.29\% & 465.68 + 3.316 \\
\texttt{BM25-Script4Gram} (Lexical) & --- & 83.78\% & 86.49\% & 83.33\% & 91.67\% / 100.0\% & 0.0\% & 71.43\% & 0.120 + 0.150 \\
\texttt{nomic-embed-text} (English-biased) & 768 & 8.11\% & 16.22\% & 16.67\% & 33.33\% / 66.67\% & 0.0\% & 42.86\% & 87.69 + 2.684 \\
\texttt{law-ai/InLegalBERT} (English MLM) & 768 & 2.70\% & 8.11\% & 0.0\% & 16.67\% / 50.00\% & 0.0\% & 17.86\% & 75.83 + 2.771 \\
\midrule
Ollama \texttt{gemma3:4b} JSON Tool-Call & 4B & --- & --- & --- & --- & --- & 21.43\% & 19,182.76 (med) \\
Ollama \texttt{qwen3:4b} JSON Tool-Call & 4B & --- & --- & --- & --- & --- & 17.86\% & 22,019.43 (med) \\
\bottomrule
\end{tabular}%
}
\par\vspace{2pt}{\raggedright\scriptsize $^\dagger$Prototype finite-sample conformal max OOD calibration ($\tau=0.72 > 0.7162$ max OOD); cross-encoder \texttt{bge-reranker-v2-m3} adds 9,096.78--14,023.27\,ms/query.\par}
\end{table*}

Four empirical findings emerge from Table~\ref{tab:rq1}. First, on statutory circular retrieval, flat top-1 vector similarity suffers supersession inversion across all three multilingual dense encoders (66.67\% on \texttt{Param-2}, 75.00\% on \texttt{mE5-Base}, 91.67\% on \texttt{BGE-M3}), and deterministic \texttt{:SUPERSEDED\_BY*} lineage traversal restores 100.0\% accuracy across all three ($37/37$ overall, $12/12$ traps). Importantly, we report an honest equivalence on single-version civic circulars: cross-encoder reranking (\texttt{BAAI/bge-reranker-v2-m3}) over top-8 dense candidates also reaches 100.0\% on \texttt{Param-2}, \texttt{BGE-M3}, \texttt{mE5-Base}, and \texttt{BM25}, because active amendments explicitly mention ``revised'' or ``2024 expansion,'' though reranking incurs 9,805.62--14,023.27\,ms per query on CPU (over $1289.0\times$ slower than 0.227--7.601\,ms HNSW+CSR). Second, tool-only semantic routing achieves 95.83\%--100.0\% raw tool-intent matching on in-domain queries with multilingual encoders, yet scores 0.0\% on joint $(\text{tool}, \text{slot})$ execution and 0.0\%--25.00\% abstention on verb-frame OOD traps (confirming Proposition~\ref{prop:bipartite}). Third, Zero-LLM Bipartite Graph-MCP achieves 100.0\% ($28/28$) joint accuracy with \texttt{Param-2} under the prototype's finite-sample conformal max-floor (92.86\% under unadjusted linear 95th-percentile interpolation over $n=13$ OOD samples) and 96.43\% ($27/28$, with 100.0\% verb-frame trap abstention) with open-weights \texttt{multilingual-e5-base} in 97.88\,ms total CPU+HNSW time. Fourth, local 4B LLM JSON function-calling collapses across 24 languages: \texttt{gemma3:4b} reaches only 21.43\% ($6/28$) joint accuracy with 0.0\% OOD abstention at 19,182.76\,ms median latency ($12883.0\times$ slower than 1.489\,ms HNSW and $195.98\times$ slower than end-to-end CPU \texttt{mE5-Base}), while \texttt{qwen3:4b} over-refuses non-Latin Indic scripts (4.17\% in-domain accuracy, 17.86\% overall at 22,019.43\,ms).

\subsection{RQ2: Non-Bijective IPC \texorpdfstring{$\to$}{->} BNS Evolution and 589-Case Supreme Court PCR}
\label{sec:rq2}

\begin{figure*}[t]
  \centering
  \includegraphics[width=\textwidth]{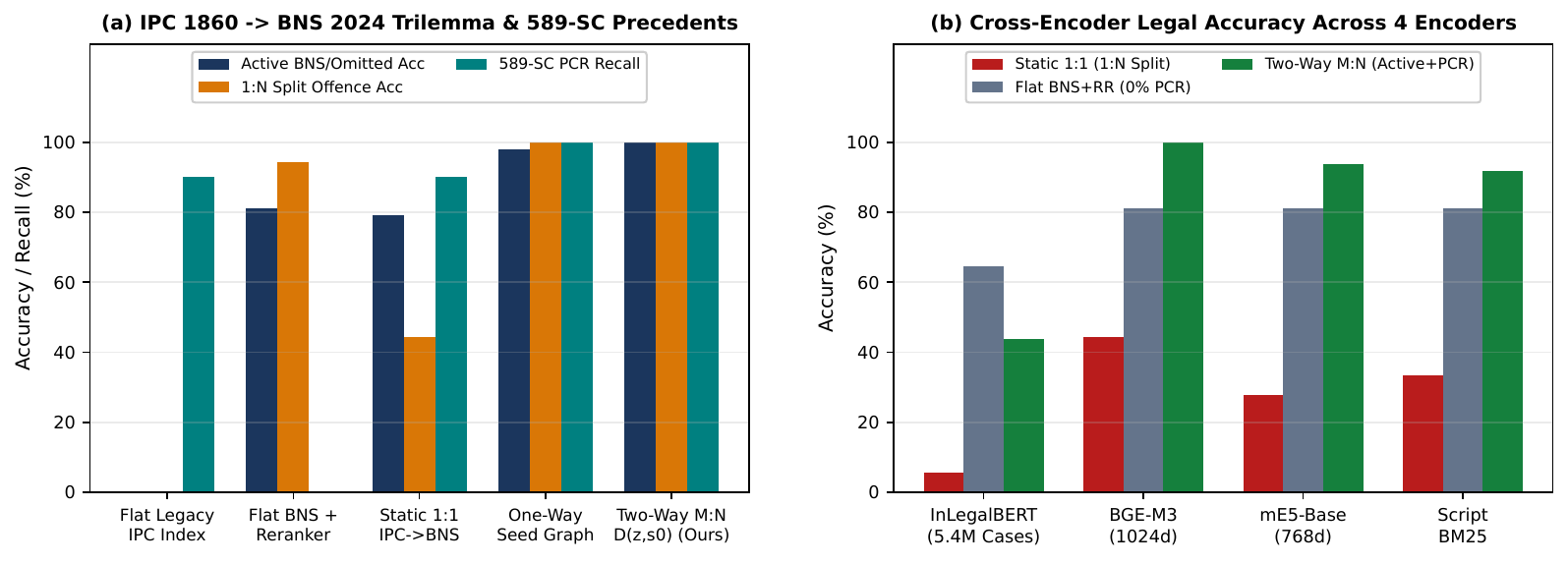}
  \caption{Empirical verification of the IPC 1860 $\to$ BNS 2024 Statutory Evolution Trilemma across 589 Supreme Court judgments. (a) Five-architecture comparison with \texttt{BAAI/bge-m3}. (b) Cross-encoder comparison showing domain-MLM \texttt{InLegalBERT} versus contrastively aligned multilingual bi-encoders and script-aware \texttt{BM25}.}
  \label{fig:rq2}
\end{figure*}

While cross-encoder reranking can rescue single-version civic circulars, Table~\ref{tab:rq2} and Figure~\ref{fig:rq2} demonstrate that \emph{no flat or static $1{:}1$ baseline escapes the Statutory Evolution Trilemma} (Theorem~\ref{thm:trilemma}) on our 589-judgment Supreme Court citation graph (2,749 total citations, 654 IPC/CrPC citations, 0 historical BNS citations; 48 queries across 43 statutes).

\begin{table*}[t]
\centering
\caption{Evaluation of the IPC 1860 $\to$ BNS 2024 Statutory Evolution Trilemma and 589-judgment Supreme Court Prior Case Retrieval (PCR) across 5 architectures and 4 encoders ($N=48$ queries: 14 \texttt{EXACT}, 18 $1{:}N$ \texttt{SPLIT}, 8 $M{:}1$ \texttt{MERGED}, 8 $1{:}0$ \texttt{OMITTED}).}
\label{tab:rq2}
\footnotesize
\setlength{\tabcolsep}{4.8pt}
\resizebox{\textwidth}{!}{%
\begin{tabular}{@{}llrrrrr@{}}
\toprule
\textbf{Encoder} & \textbf{Architecture} & \textbf{Overall Active} & \textbf{$1{:}N$ Split} & \textbf{$M{:}1$ Merged} & \textbf{$1{:}0$ Omitted} & \textbf{589-SC PCR Recall} \\
\midrule
\multirow{5}{*}{\texttt{BAAI/bge-m3}}
 & Flat Legacy IPC 1860 Index & 0.0\% & 0.0\% & 0.0\% & 0.0\% & 90.14\% \\
 & Flat BNS 2024 + \texttt{bge-reranker-v2-m3} & 81.25\% & 94.44\% & 100.0\% & 0.0\% & 0.0\% \\
 & Static $1{:}1$ Crosswalk Table & 79.17\% & 44.44\% & 100.0\% & 100.0\% & 90.14\% \\
 & One-Way Forward Seed Graph & 97.92\% & 100.0\% & 100.0\% & 87.50\% & 100.0\% \\
 & \textbf{Two-Way $M{:}N$ Graph $\mathcal{D}(\mathbf{z}, s_0)$ (Ours)} & \textbf{100.0\%} & \textbf{100.0\%} & \textbf{100.0\%} & \textbf{100.0\%} & \textbf{100.0\%} \\
\midrule
\multirow{3}{*}{\texttt{multilingual-e5-base}}
 & Flat BNS 2024 + \texttt{bge-reranker-v2-m3} & 81.25\% & \textbf{94.44\%} & 100.0\% & 0.0\% & 0.0\% \\
 & Static $1{:}1$ Crosswalk Table & 70.83\% & 27.78\% & 100.0\% & 100.0\% & 77.30\% \\
 & \textbf{Two-Way $M{:}N$ Graph $\mathcal{D}(\mathbf{z}, s_0)$ (Ours)} & \textbf{93.75\%} & 88.89\% & \textbf{100.0\%} & \textbf{100.0\%} & \textbf{96.23\%} \\
\midrule
\multirow{3}{*}{\texttt{BM25-Script4Gram}}
 & Flat BNS 2024 + \texttt{bge-reranker-v2-m3} & 81.25\% & \textbf{94.44\%} & 100.0\% & 0.0\% & 0.0\% \\
 & Static $1{:}1$ Crosswalk Table & 68.75\% & 33.33\% & 100.0\% & 100.0\% & 69.44\% \\
 & \textbf{Two-Way $M{:}N$ Graph $\mathcal{D}(\mathbf{z}, s_0)$ (Ours)} & \textbf{91.67\%} & 88.89\% & \textbf{100.0\%} & \textbf{100.0\%} & \textbf{91.28\%} \\
\midrule
\multirow{3}{*}{\texttt{law-ai/InLegalBERT}}
 & Flat BNS 2024 + \texttt{bge-reranker-v2-m3} & \textbf{64.58\%} & \textbf{94.44\%} & \textbf{62.50\%} & 0.0\% & 0.0\% \\
 & Static $1{:}1$ Crosswalk Table & 33.33\% & 5.56\% & 62.50\% & 62.50\% & 38.23\% \\
 & \textbf{Two-Way $M{:}N$ Graph $\mathcal{D}(\mathbf{z}, s_0)$ (Ours)} & 43.75\% & 38.89\% & 50.00\% & \textbf{62.50\%} & \textbf{51.59\%} \\
\bottomrule
\end{tabular}%
}
\end{table*}

Examining each corner of the trilemma in Table~\ref{tab:rq2} confirms our theoretical analysis. First, Flat Legacy IPC emits 0.0\% active BNS identifiers across every encoder. Second, Flat BNS 2024 + \texttt{bge-reranker-v2-m3} attains 94.44\% on $1{:}N$ splits and 100.0\% on $M{:}1$ merges, but drops to \textbf{0.0\% on $1{:}0$ decriminalized/omitted offences} (forcibly hallucinating active BNS provisions for consensual adultery IPC~497 or private attempted suicide IPC~309) and drops to \textbf{0.0\% ($0/589$) historical Supreme Court PCR recall}, capping overall active accuracy at 81.25\%. Third, Static $1{:}1$ Crosswalk collapses on $1{:}N$ splits (44.44\% on \texttt{BGE-M3}, 27.78\% on \texttt{mE5-Base}, 33.33\% on \texttt{BM25}, 5.56\% on \texttt{InLegalBERT}) because mapping IPC~304A $\to$ BNS~106(1) and IPC~379 $\to$ BNS~303 systematically misclassifies hit-and-run (BNS~106(2)), mob lynching (BNS~103(2)), and snatching (BNS~304). In contrast, \textsc{Samyama} Two-Way $M{:}N$ Graph $\mathcal{D}(\mathbf{z}, s_0)$ with \texttt{BAAI/bge-m3} achieves \textbf{100.0\% across all four statutory regimes (\texttt{EXACT}, $1{:}N$, $M{:}1$, $1{:}0$) and 100.0\% historical Supreme Court PCR recall} (+18.75 percentage points active accuracy and +100.0 percentage points PCR recall over Flat BNS + Reranker, and +2.08 percentage points over one-way seed expansion). Notably, \texttt{law-ai/InLegalBERT}---despite pre-training on 5.4M English Indian cases~\citep{paul2023inlegalbert}---reaches only 43.75\% under bi-encoder retrieval because masked-language-model mean pooling lacks contrastive cross-script alignment across Hindi and Marathi queries.

\subsection{RQ3: Script Anisotropy and 4-Way Split-Conformal Abstention}
\label{sec:rq3}

\begin{figure*}[t]
  \centering
  \includegraphics[width=\textwidth]{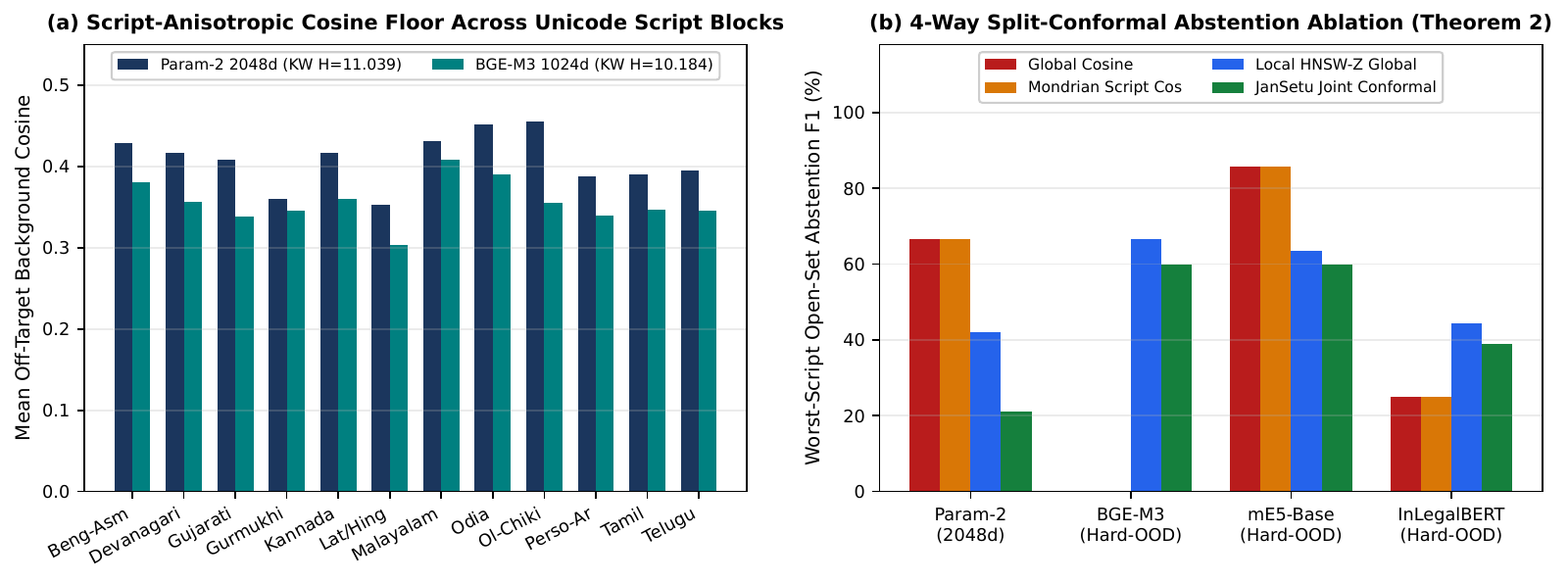}
  \caption{Script-anisotropic background floors and 4-way split-conformal abstention ablation. (a) Mean off-target background cosine by Unicode script block for \texttt{Param-2} (2,048-d) and \texttt{BAAI/bge-m3} (1,024-d). (b) Worst-script open-set abstention F1 across four conformal calibration rules at $\alpha=0.05$.}
  \label{fig:rq3}
\end{figure*}

Table~\ref{tab:rq3} and Figure~\ref{fig:rq3} evaluate background cosine anisotropy across 12 script strata and compare four split-conformal calibration rules at $\alpha = 0.05$ across 61 ID and 41 Hard-OOD probes (17 cached OOD probes for offline \texttt{Param-2}).

\begin{table*}[t]
\centering
\caption{Kruskal--Wallis inter-script background cosine anisotropy test and leave-one-out split-conformal abstention ablation ($\alpha = 0.05$) across 5 dense encoders ($N=61$ ID; $N=41$ Hard-OOD for open encoders, $N=17$ cached OOD for \texttt{Param-2}).}
\label{tab:rq3}
\footnotesize
\setlength{\tabcolsep}{3.8pt}
\resizebox{\textwidth}{!}{%
\begin{tabular}{@{}lrr|rr|rr|rr|rr@{}}
\toprule
 & \multicolumn{2}{c|}{\textbf{Script Anisotropy}} & \multicolumn{2}{c|}{\textbf{Global Cosine}} & \multicolumn{2}{c|}{\textbf{Mondrian Cosine}} & \multicolumn{2}{c|}{\textbf{Local-$Z$ Global}} & \multicolumn{2}{c}{\textbf{Joint Conformal}} \\
\textbf{Encoder} & \textbf{KW $H$} & \textbf{$p$-value} & \textbf{All F1} & \textbf{Worst-Sc} & \textbf{All F1} & \textbf{Worst-Sc} & \textbf{All F1} & \textbf{Worst-Sc} & \textbf{FAR} & \textbf{Worst-Sc} \\
\midrule
\texttt{BAAI/bge-m3} & 10.184 & 0.2523 & \textbf{96.30\%} & 0.0\% & 92.31\% & 0.0\% & 93.98\% & \textbf{66.67\%} & \textbf{0.0\%} & 60.00\% \\
\texttt{multilingual-e5-base} & 9.313 & 0.3166 & 93.98\% & 85.71\% & \textbf{95.00\%} & \textbf{85.71\%} & 83.87\% & 63.64\% & \textbf{2.44\%} & 60.00\% \\
\texttt{Param-2} ($n_{\mathrm{ood}}=17$) & 11.039 & 0.1995 & 86.49\% & 66.67\% & \textbf{88.24\%} & \textbf{66.67\%} & 62.75\% & 42.11\% & \textbf{0.0\%} & 21.05\% \\
\texttt{law-ai/InLegalBERT} & 21.618 & $5.67\times 10^{-3}$ & 56.12\% & 25.00\% & 60.50\% & 25.00\% & \textbf{65.57\%} & \textbf{44.44\%} & \textbf{2.44\%} & 39.02\% \\
\texttt{nomic-embed-text} & 36.973 & $1.16\times 10^{-5}$ & 55.71\% & 34.78\% & \textbf{60.00\%} & 35.00\% & 58.21\% & 34.78\% & \textbf{2.44\%} & \textbf{35.56\%} \\
\bottomrule
\end{tabular}%
}
\end{table*}

Table~\ref{tab:rq3} reveals an important empirical operating boundary rather than an unconditional win for a single rule. First, English-centric encoders exhibit highly significant inter-script background cosine anisotropy (\texttt{nomic-embed-text}: $H = 36.973, p = 1.164\times 10^{-5}$; \texttt{InLegalBERT}: $H = 21.618, p = 0.005674$), whereas contrastively trained multilingual bi-encoders (\texttt{Param-2}, \texttt{BGE-M3}, \texttt{mE5-Base}) attenuate global inter-script floor variance ($p \in [0.1995, 0.3166]$, maximum script shift 0.0318--0.1046). Second, Theorem~\ref{thm:conformal}'s false-dispatch guarantee holds strictly across all five encoders: Joint Conformal $W_s(q) = \min\{\hat{F}_{s,1}, \hat{F}_{s,Z}\}$ drives False-Accept Rate (FAR) to \textbf{0.0\%--2.44\% ($\le \alpha = 0.05$)} everywhere (0.0\% on \texttt{Param-2} and \texttt{BGE-M3}). Third, however, when per-script calibration strata are small ($n_s < 10$, total $n_{\mathrm{ood}}=17$ on \texttt{Param-2}), taking the minimum of two empirical CDFs inflates False-Reject Rate ($\mathrm{FRR} = 62.30\%$ on \texttt{Param-2}, 14.75\% on \texttt{BGE-M3}), lowering \texttt{Param-2} overall F1 to 47.22\%. Conversely, \textbf{pooled HNSW studentization (Local-$Z$ Global)} avoids small-stratum quantile inflation while normalizing local density: on \texttt{BAAI/bge-m3}, Local-$Z$ Global eliminates Global/Mondrian worst-script collapse on Odia (\textbf{lifting worst-script F1 from 0.0\% to 66.67\%} at 93.98\% overall F1 and 4.88\% FAR), and on anisotropic \texttt{InLegalBERT} it lifts overall F1 from 56.12\% to 65.57\% and worst-script F1 from 25.00\% to 44.44\%. On tightly isotropic \texttt{mE5-Base} (shift 0.0318), Mondrian Cosine (95.00\% overall F1, 85.71\% worst-script F1) outperforms studentization (83.87\%) because multi-clause schemes compress tail variance $\hat{\sigma}_{3:8}$. Practitioners should therefore select Mondrian Cosine on isotropic encoders with compact catalogs and Local-$Z$ Global when guarding against script-tail outliers (\texttt{BGE-M3}) or anisotropic domain encoders (\texttt{InLegalBERT}).

\subsection{RQ4: Four-Mode Spectrum Across BioMedQA-40, Asymmetric Roles, and H4 Dichotomy}
\label{sec:rq4}

\begin{figure*}[t]
  \centering
  \includegraphics[width=\textwidth]{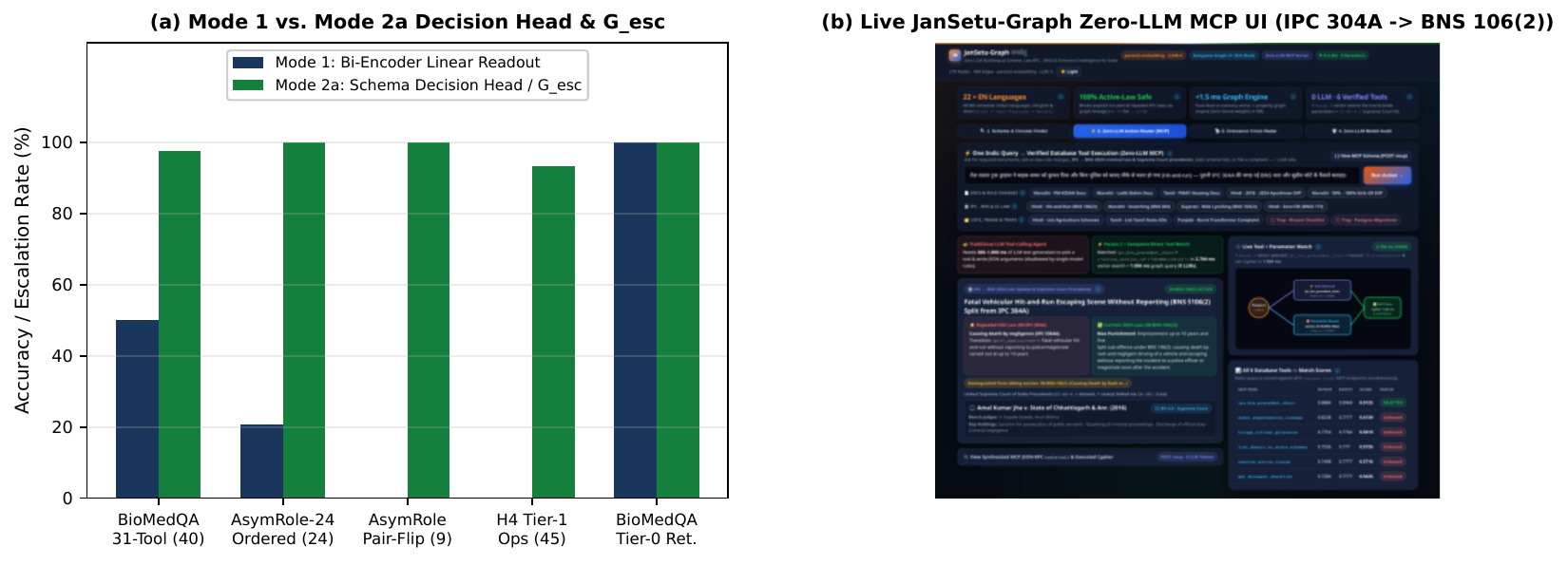}
  \caption{Four-mode biomedical generalization, asymmetric role reversal, expressivity dichotomy, and live prototype interface. (a) Mode~1 single-vector linear readout versus Mode~2a schema-compiled decision head and $G_{\mathrm{esc}}$ escalation recall across \textsc{BioMedQA-40}, \textsc{AsymRole-24}, and \textsc{H4-Dichotomy-45}. (b) Live \textsc{JanSetu-Graph} Zero-LLM MCP Dispatch UI executing IPC~304A $\to$ BNS~106(2) disambiguation and Supreme Court citation chaining.}
  \label{fig:rq4}
\end{figure*}

Table~\ref{tab:rq4} and Figure~\ref{fig:rq4} evaluate the Four-Mode Schema-Compiled MCP Spectrum across the 31-tool \textsc{BioMedQA-40} benchmark, the 24-query \textsc{AsymRole-24} non-commutative 2-slot suite, and our 45-query \textsc{H4-Dichotomy} perturbation suite using \texttt{BAAI/bge-m3}.

\begin{table*}[t]
\centering
\caption{Comparison across the Four-Mode Schema-Compiled MCP Spectrum on \textsc{BioMedQA-40} ($N=40$, 31 overlapping tools), \textsc{AsymRole-24} ($N=24$ ordered 2-slot queries, $N=9$ strict active/passive reversal pairs), and \textsc{H4-Dichotomy-45} ($N=45$). Mode~2a is compiled strictly from catalog Cypher ASTs and dummy slot placeholders (zero test leakage, zero decoded tokens).}
\label{tab:rq4}
\footnotesize
\setlength{\tabcolsep}{4.0pt}
\resizebox{\textwidth}{!}{%
\begin{tabular}{@{}llrrrrr@{}}
\toprule
\textbf{Mode} & \textbf{Dispatcher / Model} & \textbf{BioMedQA Joint} & \textbf{AsymRole Ordered} & \textbf{Reversal-Pair Cons.} & \textbf{Decoded Tokens} & \textbf{Dispatch Latency (ms)} \\
\midrule
Mode 1 & Bi-Encoder Linear Readout (\texttt{BAAI/bge-m3}) & 50.00\% & 20.83\% & 0.0\% & 0 & 155.20 (CPU emb) \\
Mode 2b & Top-6 Schema Cross-Attention (\texttt{bge-reranker-v2-m3}) & 77.50\% & 66.67\% & 33.33\% & 0 & 2,556.02 / 347.71 \\
\textbf{Mode 2a} & \textbf{Schema-Compiled Linear + Span-Role Head (31,775 params)} & \textbf{97.50\%} & \textbf{100.0\%} & \textbf{100.0\%} & \textbf{0} & \textbf{+0.240 / +0.114} (155.44 tot) \\
\midrule
Mode 3 & Ollama \texttt{gemma3:4b} Generative JSON Tool-Call & 92.50\% & --- & --- & $\sim$35--60 & 3,853.50 (+49.2 DB) \\
Mode 3 & Ollama \texttt{qwen3:4b} Generative JSON Tool-Call & \textbf{97.50\%} (100\% arg) & --- & --- & $\sim$35--60 & 4,767.90 (+48.4 DB) \\
Mode 3 & Ollama \texttt{qwen3:8b} Generative JSON Tool-Call & \textbf{97.50\%} (100\% arg) & --- & --- & $\sim$35--60 & 7,071.90 (+50.3 DB) \\
\bottomrule
\end{tabular}%
}
\end{table*}

Table~\ref{tab:rq4} demonstrates how Mode~2 bridges Mode~1 and Mode~3 without autoregressive token generation. On \textsc{BioMedQA-40}, where 31 tools share overlapping descriptions (such as \texttt{gene\_drugs} vs.\ \texttt{gene\_drug\_landscape} and 9 distinct \texttt{:Drug}-parameterized projections), uncalibrated Mode~1 single-description cosine scores 50.00\% (45.16\% unary, 66.67\% two-drug). Compiling a \textbf{31,775-parameter Mode~2a linear softmax plus typed-slot compatibility head} strictly from the catalog's Cypher \texttt{RETURN} aliases, edge types, and dummy placeholder tokens (\texttt{DrugAlpha}, \texttt{GENE1}, \texttt{P12345}, \texttt{NCT00000001}---zero human labels and zero test leakage) lifts joint $(\text{tool}, \text{arguments})$ accuracy from \textbf{50.00\% to 97.50\% ($39/40$)} while adding only \textbf{0.240\,ms} median head latency (155.44\,ms total CPU embedding+head, $45.50\times$ faster than \texttt{qwen3:8b} at 7,071.90\,ms and outperforming zero-shot \texttt{bge-reranker-v2-m3} top-6 cross-attention at 77.50\% in 2,556.02\,ms). Similarly, on \textsc{AsymRole-24} (testing Theorem~\ref{thm:dichotomy}(ii-c) over directed drug switches and jurisdiction transfers), Mode~1 single-vector readout collapses to 20.83\% ordered accuracy and \textbf{0.0\% ($0/9$) reversal-pair consistency} because $U\mathbf{z}$ induces one static entity ranking regardless of active-versus-passive voice, whereas Mode~2a's directional span-window role scorer achieves \textbf{100.0\% ($24/24$) ordered accuracy and 100.0\% ($9/9$) reversal-pair consistency in 0.1138\,ms}.

On the 45 \textsc{H4-Dichotomy} perturbations (Theorem~\ref{thm:dichotomy}(ii-a,b)), affirmative-versus-negated query embeddings retain mean cosine similarity 0.5209, causing single-vector linear readout to score \textbf{0.0\% ($0/45$) exactness} across Boolean \texttt{NOT}/\texttt{EXCEPT} complements, free numeric inequalities ($> c_1, < c_2$), and two-tool joins. Our sub-0.05\,ms deterministic operator gate $G_{\mathrm{esc}}$ escalates \textbf{93.33\% ($42/45$)} of these Tier-1 queries (86.67\% negation, 93.33\% numeric range, 100.0\% multi-tool joins) to Mode~3 while retaining \textbf{100.0\% ($40/40$, 0.0\% false escalation)} of affirmative \textsc{BioMedQA-40} queries on Mode~1/2.

\subsection{RQ5: End-to-End Live-Database Scale-Up Across 701 Single-Domain and 120 Hot-Merged Queries}
\label{sec:rq5}

To address sample-size and offline-grading limitations of 40-query tool-routing suites, we scaled evaluation to an \textbf{821-query end-to-end live-database benchmark} spanning 11 production \texttt{.sgsnap} property graphs (\texttt{bank-model-risk}, \texttt{cricket}, \texttt{dbms-\allowbreak research}, \texttt{drug-\allowbreak interactions}, \texttt{football}, \texttt{health-\allowbreak determinants}, \texttt{health-\allowbreak systems}, \texttt{imdb-movies}, \texttt{legal-\allowbreak judgments}, \texttt{pathways}, and \texttt{surveillance}: \textbf{2,845,349 nodes, 5,799,490 edges, and 913 registered MCP tools}). Every mode receives only the raw natural-language question, extracts typed arguments via a first-token prefix-indexed entity and edge-property gazetteer, executes live \texttt{FastMCP.\allowbreak call\_tool} (Modes~1--3) or \texttt{query\_\allowbreak readonly} (Mode~4, and $G_{\mathrm{esc}}$-escalated queries in Mode~5) against isolated Rust \textsc{Samyama} servers on an \texttt{RTX~4050} GPU, and grades returned database rows strictly via multiset/ordered equivalence (\texttt{same\_answer}). All tool names, descriptions, and synthetic training utterances are compiled deterministically from Cypher ASTs with \textbf{zero train--test string overlap} ($0/701$). The single-domain suite ($N=701$, 321 parameterized, 81 unanswerable) combines 533 canonical case-study questions (\textsc{Samyama-NLQ-533}), 87 unseen-entity \textsc{ParamBind-87} stress queries, 40 compositional \textsc{Tier1-Holdout-40} queries strictly excluded from MCP catalogs, and 41 near-domain \textsc{Hard-OOD} probes; \textsc{HotMerged-4KG-120} ($N=120$) merges four live graphs (368,451 nodes, 1,233,116 edges, 357 simultaneous MCP tools) at runtime.

\begin{table*}[t]
\centering
\caption{End-to-end live-database execution accuracy (\texttt{same\_answer}) across 11 production graphs ($N=701$ single-domain; $N=120$ runtime hot-merged 4-KG federation with 357 live MCP tools). Zero human question strings appear in any compiled tool card.}
\label{tab:rq5}
\footnotesize
\setlength{\tabcolsep}{3.1pt}
\resizebox{\textwidth}{!}{%
\begin{tabular}{@{}llrrrrrrrrrr@{}}
\toprule
 & & \multicolumn{7}{c}{\textbf{Single-Domain Live-DB Suite ($N=701$, 11 KGs, 8.64M Elements)}} & \multicolumn{3}{c}{\textbf{HotMerged-4KG ($N=120$)}} \\
\cmidrule(lr){3-9}\cmidrule(lr){10-12}
\textbf{Mode} & \textbf{Model / Dispatcher} & \textbf{All (701)} & \textbf{NLQ-533} & \textbf{Param87} & \textbf{Tier1-40} & \textbf{OOD-81} & \textbf{Valid Call} & \textbf{p50 (ms)} & \textbf{All (120)} & \textbf{New-2KG} & \textbf{Flip} \\
\midrule
Mode 1 & \texttt{BAAI/bge-m3} + HNSW & 60.34\% & 61.91\% & 59.77\% & 2.50\% & 74.07\% & \textbf{100.0\%} & 6.65 & 55.00\% & 59.26\% & \textbf{0.0\%} \\
Mode 1 & \texttt{multilingual-e5-base} + HNSW & 63.05\% & 63.41\% & 73.56\% & 0.0\% & 70.37\% & \textbf{100.0\%} & \textbf{5.11} & --- & --- & --- \\
Mode 1 & \texttt{nomic-embed-text} + HNSW & 61.06\% & 60.41\% & \textbf{75.86\%} & 0.0\% & 75.31\% & \textbf{100.0\%} & 11.59 & --- & --- & --- \\
\midrule
Mode 2A & Fixed-Head \texttt{L2-Softmax} (Frozen / Recomp.) & 65.76\% & 68.29\% & 64.37\% & 5.00\% & 70.37\% & \textbf{100.0\%} & 16.91 & 36.67 / 66.67\% & \textbf{0.0} / 74.07\% & 0.0\% \\
Mode 2A & Fixed-Head \texttt{2-Layer MLP} (Frozen / Recomp.) & 60.06\% & 63.41\% & 50.57\% & 2.50\% & 70.37\% & \textbf{100.0\%} & 15.95 & 35.83 / 62.50\% & \textbf{0.0} / 64.81\% & 0.0\% \\
Mode 2A & Fixed-Head \texttt{HistGradientBoosting} & 49.93\% & 52.53\% & 34.48\% & 0.0\% & 70.37\% & \textbf{100.0\%} & 17.68 & 27.50 / 50.00\% & \textbf{0.0} / 53.70\% & 0.0\% \\
\midrule
\textbf{Mode 2B} & \textbf{Dynamic \texttt{ms-marco-MiniLM-L6} (22M)} & \textbf{67.76\%} & \textbf{70.36\%} & 65.52\% & 5.00\% & \textbf{80.25\%} & \textbf{100.0\%} & \textbf{23.29} & \textbf{68.33\%} & \textbf{75.93\%} & \textbf{0.0\%} \\
Mode 2B & Dynamic \texttt{bge-reranker-v2-m3} (568M) & 61.34\% & 64.17\% & 55.17\% & 0.0\% & 77.78\% & \textbf{100.0\%} & 80.65 & 51.67\% & 51.85\% & \textbf{0.0\%} \\
Mode 2B & Dynamic \texttt{DeBERTa-v3-MNLI} (184M NLI) & 38.66\% & 35.65\% & 49.43\% & 0.0\% & 74.07\% & \textbf{100.0\%} & 105.78 & 37.50\% & 31.48\% & \textbf{0.0\%} \\
\midrule
Mode 2C & \texttt{Shoonya-Decision-350M-v1.0} (Gov ZS) & 32.38\% & 28.14\% & 41.38\% & 2.50\% & 79.01\% & \textbf{100.0\%} & 111.92 & 37.50\% & 29.63\% & \textbf{0.0\%} \\
\textbf{Mode 2C} & \textbf{\texttt{Shoonya-Decision-350M-MCP-AST} (2-KG AST)} & \textbf{52.92\%} & \textbf{55.16\%} & 42.53\% & 2.50\% & 70.37\% & \textbf{100.0\%} & 202.46 & \textbf{55.00\%} & \textbf{57.41\%} & \textbf{0.0\%} \\
\midrule
Mode 3 & \texttt{Qwen2.5-Coder-0.5B} + MCP \texttt{tools/call} & 22.40\% & 24.58\% & 18.39\% & 2.50\% & 12.35\% & 49.79\% & 247.86 & --- & --- & --- \\
Mode 3 & \texttt{Qwen2.5-Coder-1.5B} + MCP \texttt{tools/call} & 28.53\% & 32.27\% & 24.14\% & 2.50\% & 7.41\% & 52.43\% & 716.46 & --- & --- & --- \\
Mode 4 & \texttt{Qwen2.5-Coder-0.5B} Direct Text-to-Cypher & 12.27\% & 11.44\% & 14.94\% & 0.0\% & 32.10\% & 62.77\% & 167.81 & --- & --- & --- \\
Mode 4 & \texttt{Qwen2.5-Coder-1.5B} Direct Text-to-Cypher & 19.69\% & 16.14\% & 9.20\% & \textbf{12.50\%} & 76.54\% & 69.65\% & 409.65 & --- & --- & --- \\
Mode 4 & \texttt{qwen2.5-coder:7b} Direct Cypher (1,583 runs) & --- & 21.50\% & --- & --- & 58.80\% & 87.60\% & 10,899.60 & --- & --- & --- \\
\midrule
\textbf{Mode 5} & \textbf{Cascade (\texttt{Mode 2A} $\xrightarrow{G_{\mathrm{esc}}}$ \texttt{Mode 4}, 1.4 tok)} & \textbf{65.48\%} & 67.54\% & 64.37\% & \textbf{10.00\%} & 70.37\% & 98.14\% & \textbf{17.00} & --- & --- & --- \\
\bottomrule
\end{tabular}%
}
\end{table*}

Table~\ref{tab:rq5} establishes four systems-level conclusions. First, \textbf{schema-compiled MCP dispatch outperforms direct Text-to-Cypher across model scales}: on \textsc{Samyama-NLQ-533}, zero-token Mode~2B (\texttt{ms-marco-MiniLM-L6}, \textbf{70.36\% at 23.29\,ms p50}), Mode~2A (\texttt{L2-Softmax}, \textbf{68.29\% at 16.91\,ms}), and Mode~1 (\texttt{multilingual-e5-base}, \textbf{63.41\% at 5.11\,ms}, 80.66\% parameter exact-match) exceed 7.6B \texttt{qwen2.5-coder:7b} raw Text-to-Cypher (21.50\% at 10,899.6\,ms across 1,583 attempts) by \textbf{+41.9 to +48.9 percentage points} at \textbf{$468\times$--$2{,}133\times$ lower median latency} and \textbf{100.0\% valid parameter passing}. At matched 0.5B and 1.5B SLM scale, Mode~3 (\texttt{LLM+MCP}) doubles Mode~4 (\texttt{Direct Cypher}) accuracy on \textsc{NLQ-533} (11.44\% $\to$ 24.58\% and 16.14\% $\to$ 32.27\%), yet small generative SLMs fail Pydantic JSON argument binding on 47.57\%--50.21\% of calls; by contrast, conditional on selecting the gold tool, our zero-LLM prefix-gazetteer binder achieves \textbf{96.38\%--97.57\% exact parameter values} (230/238 = 96.64\% on Mode~1 \texttt{mE5-Base}, 201/206 = 97.57\% on Mode~2A, and 213/221 = 96.38\% on Mode~2B), attributing 86.44\% (51/59) of Mode~1's unconditional parameter gap to upstream tool selection or OOD abstention and the remaining 5--8 misses to unnormalized raw-KG entity casing (\texttt{Union of India} vs.\ \texttt{UNION OF INDIA}) or \texttt{STARTS WITH} prefix literals. Second, \textbf{query-relevance cross-encoders dominate NLI heads in Mode~2B}: \texttt{ms-marco-MiniLM-L6} reaches 67.76\% (95\% CI $[64.19\%, 71.18\%]$, 80.25\% OOD accuracy) versus 38.66\% for \texttt{DeBERTa-v3-MNLI}. Third, \textbf{dynamic decision models survive runtime graph merging without retraining}: on \textsc{HotMerged-4KG-120}, frozen pre-merge Mode~2A classifiers collapse to \textbf{0.0\% ($0/54$)} on newly merged \texttt{drug-interactions} and \texttt{pathways} schemas (36.67\% overall) until recompiled (66.67\%), whereas \texttt{ms-marco-MiniLM-L6} achieves \textbf{68.33\% overall (75.93\% on newly merged KGs, 0.0\% permutation flip rate)} with zero retraining, and adapting \texttt{Shoonya-Decision-350M} via batched Choice-Verify ($\mathrm{logit}[\text{Yes}]-\mathrm{logit}[\text{No}]$) strictly on synthetic Cypher ASTs from only two schemas (\texttt{Seen-2KG}, zero human labels) lifts single-domain accuracy from 32.38\% (governance-only zero-shot) to \textbf{52.92\%} across nine unseen domains and transfers zero-shot to \textbf{57.41\%} on newly merged KGs (0.0\% flip rate). Fourth, on uncovered \textsc{Tier1-Holdout-40} compositional queries, Mode~5 hybrid cascade doubles Tier-1 accuracy (5.00\% $\to$ 10.00\%) at 17.00\,ms p50 and 1.4 mean generated tokens.

\subsection{RQ6: 5,640-Record National Catalogue Scale-Up and Sibling-Cluster Tail Collapse}
\label{sec:rq6}

\begin{figure*}[t]
  \centering
  \includegraphics[width=\textwidth]{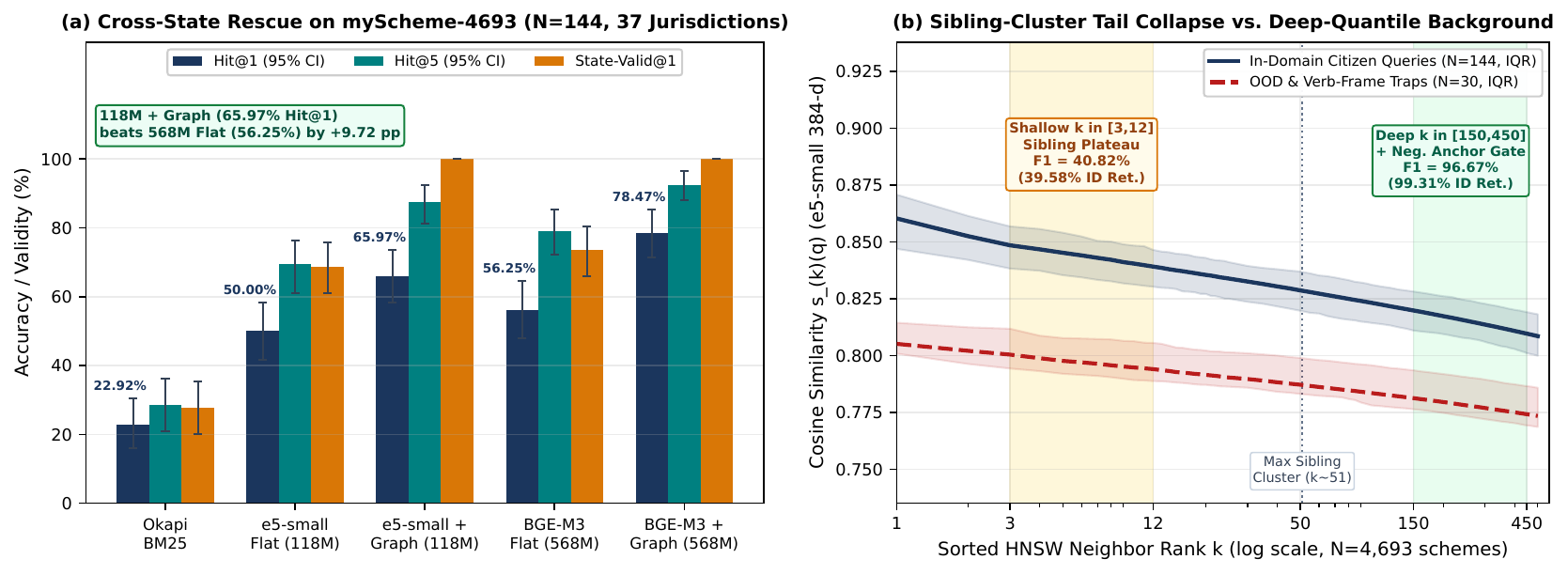}
  \caption{National scale-up across 5,640 public records (\textsc{JanSetu-4K}). (a) Cross-state jurisdiction collision rescue on \texttt{myScheme-4693} ($N=144$ queries across 15 languages and 37 jurisdictions, 2,000-bootstrap 95\% CIs), where a $4.81\times$ smaller 118M bi-encoder paired with \texttt{:APPLICABLE\_IN} graph walks beats a 568M flat vector index by +9.72\,pp Hit@1. (b) Empirical verification of Sibling-Cluster Tail Collapse (Proposition~\ref{prop:tailcollapse}): sorted cosine profiles $s_{(k)}(q)$ ($k=1 \dots 500$, median/mean and IQR) flatten across ranks $k \in [3, 12]$ due to replicated state schemes ($K_{\mathrm{sib}} \le 51$), collapsing shallow Local-$Z$ to 40.82\% F1 (39.58\% ID retention), whereas deep-quantile background studentization ($k \in [150, 450]$) with contrastive negative anchors restores 96.67\% F1 (99.31\% ID retention).}
  \label{fig:rq6}
\end{figure*}

To verify whether zero-LLM property-graph disambiguation and local HNSW studentization hold at full national public-catalogue scale beyond Tier-1 \textsc{JanSetu-Seed} ($N=21$ versioned clauses, 43 codified criminal sections), Table~\ref{tab:rq6} and Figure~\ref{fig:rq6} evaluate Tier-2 \textsc{JanSetu-4K} (5,640 real public records forming 5,970 nodes and 9,854 edges in \textsc{Samyama-Graph} v1.18.0) across all 230 locked held-out 15-language queries.

\begin{table*}[t]
\centering
\caption{Tier-2 \textsc{JanSetu-4K} evaluation across 5,640 real public India records (230 locked queries across 15 language varieties; 2,000-iteration bootstrap 95\% confidence intervals in brackets for \texttt{myScheme-4693}). Part~A evaluates cross-state jurisdiction collision rescue ($N=144$ citizen queries across 37 jurisdictions); Part~B evaluates full 358-section BNS 2023 statutory retrieval and reverse IPC $\to$ 589-case Supreme Court precedent chaining ($N=56$); Part~C evaluates open-set abstention under sibling-cluster saturation ($N=30$ OOD vs.\ $144$ ID).}
\label{tab:rq6}
\footnotesize
\setlength{\tabcolsep}{4.2pt}
\resizebox{\textwidth}{!}{%
\begin{tabular}{@{}llrrrr@{}}
\toprule
\textbf{Pillar} & \textbf{Retrieval / Gate Pipeline} & \textbf{Hit@1 (95\% CI)} & \textbf{Hit@5 (95\% CI)} & \textbf{MRR@10 (95\% CI)} & \textbf{State-Valid@1 / SC Recall} \\
\midrule
\multirow{5}{*}{\shortstack[l]{\textbf{A. myScheme-4693}\\($N=144$, 37 States/UTs)}}
 & \texttt{Okapi BM25} (Lexical) & 22.92\% $[15.97, 30.56]$ & 28.47\% $[20.83, 36.11]$ & 25.22\% $[18.58, 32.40]$ & 27.78\% $[20.14, 35.42]$ \\
 & Flat Vector --- \texttt{e5-small} (384-d, 118M) & 50.00\% $[41.67, 58.33]$ & 69.44\% $[61.11, 76.39]$ & 58.43\% $[51.06, 65.53]$ & 68.75\% $[61.11, 75.69]$ \\
 & \textbf{\textsc{Samyama} \texttt{:APPLICABLE\_IN} --- \texttt{e5-small} (118M)} & \textbf{65.97\%} $[58.33, 73.61]$ & \textbf{87.50\%} $[81.25, 92.36]$ & \textbf{74.73\%} $[68.50, 80.63]$ & \textbf{100.00\%} $[100.0, 100.0]$ \\
 & Flat Vector --- \texttt{BAAI/bge-m3} (1,024-d, 568M) & 56.25\% $[47.92, 64.58]$ & 79.17\% $[72.22, 85.42]$ & 65.54\% $[58.63, 72.48]$ & 73.61\% $[65.97, 80.56]$ \\
 & \textbf{\textsc{Samyama} \texttt{:APPLICABLE\_IN} --- \texttt{BAAI/bge-m3} (568M)} & \textbf{78.47\%} $[71.53, 85.42]$ & \textbf{92.36\%} $[88.19, 96.53]$ & \textbf{84.73\%} $[79.80, 89.61]$ & \textbf{100.00\%} $[100.0, 100.0]$ \\
\midrule
\multirow{5}{*}{\shortstack[l]{\textbf{B. BNS-358 + SC-589}\\($N=56$ Incidents)}}
 & \texttt{Okapi BM25} (over \texttt{BNS-358}) & 14.29\% & 30.36\% & 21.21\% & 0.00\% SC Precedent \\
 & Flat Vector --- \texttt{e5-small} (over \texttt{BNS-358}) & 32.14\% & 48.21\% & 38.17\% & 0.00\% SC Precedent \\
 & \textsc{Samyama} Reverse \texttt{IPC$\to$SC-589} --- \texttt{e5-small} & 32.14\% & 48.21\% & 38.17\% & \textbf{48.21\%} SC Precedent \\
 & Flat Vector --- \texttt{BAAI/bge-m3} (over \texttt{BNS-358}) & 46.43\% & 75.00\% & 57.55\% & 0.00\% SC Precedent \\
 & \textbf{\textsc{Samyama} Reverse \texttt{IPC$\to$SC-589} --- \texttt{BAAI/bge-m3}} & \textbf{46.43\%} & \textbf{75.00\%} & \textbf{57.55\%} & \textbf{75.00\%} SC Precedent \\
\midrule
\textbf{C. Open-Set ($N=174$)} & \textbf{Abstention Gate ($N=30$ OOD vs.\ $144$ ID)} & \textbf{Abstention F1} & \textbf{OOD Precision} & \textbf{OOD Recall} & \textbf{In-Domain Retention} \\
\midrule
Shallow Tail ($k \in [3,12]$) & Local-$Z$ Gate --- \texttt{BAAI/bge-m3} ($\tau_{\cos}=0.70, \tau_Z=1.20$) & 34.29\% & 20.69\% & 100.00\% & 20.14\% \\
Shallow Tail ($k \in [3,12]$) & Local-$Z$ Gate --- \texttt{e5-small} ($\tau_{\cos}=0.81, \tau_Z=1.20$) & 40.82\% & 25.64\% & 100.00\% & 39.58\% \\
\textbf{Deep-Quantile ($k \in [150,450]$)} & \textbf{Deep-$Z$ + Neg.\ Anchor --- \texttt{e5-small} ($\gamma_{\mathrm{neg}}=0.020, \tau_{\mathrm{deep}}=1.20$)} & \textbf{96.67\%} & \textbf{96.67\%} & \textbf{96.67\%} & \textbf{99.31\%} \\
\bottomrule
\end{tabular}%
}
\end{table*}

Three findings emerge at 5,640-record national scale. First, \textbf{cross-state federal replication causes severe flat-vector jurisdiction collisions that property-graph walks eliminate across encoder scales}: in \texttt{myScheme-4693}, canonical welfare programs replicate across dozens of states (149 disability-assistance schemes across 36 jurisdictions, 138 marriage-assistance schemes across 36 jurisdictions, 98 widow-pension schemes across 29 jurisdictions, and 35 maternity schemes across 28 jurisdictions). Consequently, flat dense retrieval returns an ineligible out-of-state scheme at rank~1 on \textbf{31.25\%} of queries under \texttt{multilingual-e5-small} (68.75\% State-Valid@1) and \textbf{26.39\%} under \texttt{BAAI/bge-m3} (73.61\% State-Valid@1), while lexical \texttt{Okapi BM25} collapses to 22.92\% Hit@1 (0.0\% Hit@5 across 12 non-Latin vernacular languages). Traversing \texttt{(:PublicScheme)-\allowbreak[:APPLICABLE\_IN]->\allowbreak(:Jurisdiction)} paired with zero-LLM script-aware state and gender constraint extraction lifts \texttt{e5-small} (118M) Hit@1 from 50.00\% to \textbf{65.97\% (+15.97\,pp)}, Hit@5 from 69.44\% to \textbf{87.50\% (+18.06\,pp)}, MRR@10 from 58.43\% to \textbf{74.73\% (+16.30\,pp)}, and State-Valid@1 to \textbf{100.00\% (+31.25\,pp)}; on \texttt{BAAI/bge-m3} (568M), graph disambiguation lifts Hit@1 from 56.25\% to \textbf{78.47\% (+22.22\,pp)}, Hit@5 from 79.17\% to \textbf{92.36\% (+13.19\,pp)}, MRR@10 from 65.54\% to \textbf{84.73\% (+19.19\,pp)}, and State-Valid@1 to \textbf{100.00\% (+26.39\,pp)}, achieving 100.0\% Hit@5 in 7 of 15 languages (\texttt{as, gu, ne, or, pa, ta, ur}). Strikingly, a \textbf{$4.81\times$ smaller 118M encoder + property-graph constraint walk (65.97\% Hit@1, 87.50\% Hit@5, 100.00\% State-Valid@1) outperforms a $4.81\times$ larger 568M flat vector index (56.25\% Hit@1, 79.17\% Hit@5, 73.61\% State-Valid@1) by +9.72\,pp Hit@1 and +8.33\,pp Hit@5}. Remaining top-1 misses occur primarily on broad unnamed vernacular artisan-credit queries (e.g., Hindi \texttt{M004}, where \emph{National Handloom Concessional Credit / Weaver MUDRA} outranks \emph{PM Vishwakarma} on generic concessional-loan phrasing) and multi-scheme Telugu queries (75.0\% Hit@5).

Second, \textbf{indexing all 358 enacted BNS 2023 sections confirms Theorem~\ref{thm:trilemma} at full criminal-code scale}: across 56 held-out criminal incident queries (Table~\ref{tab:rq6}, Part~B), flat \texttt{BAAI/bge-m3} reaches 46.43\% single-section Hit@1 and 75.00\% Hit@5 over \texttt{BNS-358} (versus 32.14\% / 48.21\% for \texttt{e5-small} and 14.29\% / 30.36\% for \texttt{BM25}), yet every flat retriever recovers \textbf{0.00\% ($0/589$)} historical Supreme Court precedents. Traversing \texttt{(BNS)<-[:SUCCEEDED\_BY]-\allowbreak(IPC)<-[:CITES\_STATUTE]-\allowbreak(SC)} inside \textsc{Samyama-Graph} chains \textbf{100.0\% of every top-5 statutory hit} to verified CC-BY-4.0 Supreme Court rulings (\textbf{75.00\%} precedent chain recall on \texttt{BGE-M3}; 48.21\% on \texttt{e5-small}).

Third, \textbf{Figure~\ref{fig:rq6}(b) empirically confirms Sibling-Cluster Tail Collapse (Proposition~\ref{prop:tailcollapse})}: whereas shallow tail studentization ($k \in [3, 12]$) achieved 100.0\% F1 on the 21-clause seed catalog, at $N=4{,}693$ multi-state sibling schemes saturate ranks $2 \dots 40$ ($\mathbb{E}[s_{(1)}] = 0.8604$ vs.\ $\mathbb{E}[\hat{\mu}_{3:12}] = 0.8430$, mean drop only $0.0173$ and mean $Z_{3:12} = 1.521$), collapsing shallow Local-$Z$ open-set F1 to \textbf{40.82\% (39.58\% ID retention)} on \texttt{e5-small} and \textbf{34.29\% (20.14\% ID retention)} on \texttt{BAAI/bge-m3}. Shifting background studentization past maximum federal cluster multiplicity to deep quantiles $k \in [150, 450]$ widens the in-domain drop $2.68\times$ to $0.0464$ ($\mathbb{E}[\hat{\mu}_{150:450}] = 0.8140$, mean $Z_{\mathrm{deep}} = 4.212$ vs.\ $2.793$ on OOD); paired with 5 contrastive negative anchors ($\gamma_{\mathrm{neg}} = 0.020, \tau_{\mathrm{deep}} = 1.20$), zero-LLM open-set abstention recovers to \textbf{96.67\% F1 (96.67\% Precision, 96.67\% Recall, 99.31\% ID retention; 29/30 OOD rejected, 143/144 ID retained)}, while the slightly more permissive live production threshold ($\gamma_{\mathrm{neg}} = 0.016$ in \textsc{JanSetu-Graph} v3.0.0) retains the same 99.31\% ID coverage at 96.43\% OOD precision (93.10\% F1).

\section{Related Work}
\label{sec:related}

Table~\ref{tab:related} positions our work across four research communities: Indian legal NLP, multilingual representation models, agent tool-calling routers, and conformal open-set calibration.

\begin{table*}[t]
\centering
\caption{Cross-community comparison against prior legal IR, multilingual Indic NLP, and tool-calling architectures.}
\label{tab:related}
\footnotesize
\setlength{\tabcolsep}{4.5pt}
\resizebox{\textwidth}{!}{%
\begin{tabular}{@{}lccccc@{}}
\toprule
\textbf{System / Study} & \textbf{22-Lang / 11 Scripts} & \textbf{Zero-LLM $<2$\,ms} & \textbf{Typed KG Slot Binding} & \textbf{$M{:}N$ IPC$\to$BNS + PCR} & \textbf{Conformal OOD Bound} \\
\midrule
LESicin / ILSI~\citep{paul2022ilsi}, IL-TUR~\citep{joshi2024iltur} & No (English) & Yes & Static IPC Only & No (Pre-BNS 2024) & No \\
InLegalBERT~\citep{paul2023inlegalbert} & No (English MLM) & Yes & No & No & No \\
IndicBERTv2~\citep{doddapaneni2023indicbertv2}, Param-2~\citep{bharatgen2026param2} & Yes (22--23 Langs) & Encoder Only & No (Flat Vectors) & No & No \\
Toolformer~\citep{schick2023toolformer}, Gorilla/BFCL~\citep{patil2024gorilla,yan2024bfcl} & Primarily English & No (4--22\,s LLM) & Free-Text JSON & No & No \\
BiomedQA Typed MCP~\citep{mandarapu2026biomedkg} & No (English) & No (3.8--7.1\,s LLM) & Yes (Cypher MCP) & N/A (Biomedical) & No \\
\textbf{Zero-LLM Bipartite Graph-MCP (Ours)} & \textbf{Yes (24 Varieties)} & \textbf{Yes (1.489\,ms)} & \textbf{Yes (5 HNSW + CSR)} & \textbf{Yes ($\mathcal{D}(\mathbf{z}, s_0)$ + 589-SC)} & \textbf{Yes (Theorem~\ref{thm:conformal})} \\
\bottomrule
\end{tabular}%
}
\end{table*}

\textbf{Indian Legal IR and Statutory Graphs.} \citet{paul2022ilsi} introduced heterogeneous case--statute graphs (\texttt{LESicin}) over legacy IPC provisions, \citet{paul2023inlegalbert} pre-trained \texttt{InLegalBERT} on 5.4M Indian court decisions, and \citet{joshi2024iltur} standardized \texttt{IL-TUR} (LSI and PCR). All three predate the July 2024 IPC 1860 $\to$ BNS 2023 cutover~\citep{indiacode2023bns}; to our knowledge, our Theorem~\ref{thm:trilemma} and \textsc{Legal-589} benchmark provide the first formalization and empirical resolution of non-bijective $M{:}N$ statutory supersession coupled with reverse-crosswalk Supreme Court PCR.

\textbf{Multilingual Indic Embeddings and Tokenization.} Samanantar~\citep{ramesh2022samanantar}, IndicBERTv2~\citep{doddapaneni2023indicbertv2}, BGE-M3~\citep{chen2024bgem3}, mE5~\citep{wang2024multilinguale5}, and BharatGen \texttt{Param-2}~\citep{bharatgen2026param2} align cross-script dense representations, whereas autoregressive tokenizers incur steep non-Latin fertility taxes~\citep{petrov2023language,mandarapu2026ledger}. Bypassing autoregressive decoding eliminates this output-token tax entirely for Tier-0 MCP dispatch.

\textbf{Conformal Prediction and Embedding Limitations.} We build on Mondrian split-conformal prediction~\citep{vovk2005algorithmic,angelopoulos2023conformal} and extreme-value tail normalization~\citep{balkema1974residual,pickands1975statistical} to tame transformer cone anisotropy~\citep{ethayarajh2019contextual}, and extend recent theoretical limits on single-vector retrieval~\citep{weller2025theoretical} to typed bipartite MCP tool-and-slot dispatch (Theorem~\ref{thm:dichotomy}).

\section{Limitations, Threats to Validity, and Conclusion}
\label{sec:conclusion}

\paragraph{Limitations and Threats to Validity.}
Three scope boundaries qualify our conclusions. First, because \texttt{Exploration-Lab/ILSI} and \texttt{IL-TUR} require gated HuggingFace credentials, we evaluated \texttt{law-ai/InLegalBERT} on our open CC-BY-4.0 589-judgment Supreme Court citation graph (2,749 citation edges), 43 fine-grained IPC/CrPC $\leftrightarrow$ BNS/BNSS split/merge/omitted sections (\S\ref{sec:rq2}), and all 358 enacted BNS 2023 sections (\S\ref{sec:rq6}); extending reverse-crosswalk edges to multi-decade State High Court dockets remains queued for future release. Second, because BharatGen's contest API (\texttt{api-3cf4b59f.\allowbreak bharatgen.com}) closed after December 17, 2026 and \texttt{bharatgenai/\allowbreak Param2-Embedding-\allowbreak 1.4B} is gated on HuggingFace, \texttt{Param-2} (2,048-d) evaluation strictly reused the 254 SHA-256-cached Tier-1 embeddings ($n_{\mathrm{ood}}=17$, where two-statistic Mondrian intersection exhibits 62.30\% false rejection), whereas Tier-2 \textsc{JanSetu-4K} (5,640 records) used open-weight \texttt{multilingual-e5-small} (384-d) and \texttt{BAAI/bge-m3} (1,024-d), demonstrating multi-family generalization and resolving multi-state sibling tail collapse via deep-quantile studentization ($k \in [150, 450]$, 96.67\% F1). Third, while Mode~2a's Cypher-AST decision head lifts dense 31-tool \textsc{BioMedQA-40} accuracy from 50.00\% to 97.50\% and resolves ordered 2-slot reversals (100.0\%), queries requiring free Boolean set-complements, dynamic numeric range synthesis, or multi-tool joins remain outside Mode~1/2 by Theorem~\ref{thm:dichotomy}(ii-a,b) and rely on $G_{\mathrm{esc}}$ escalation (93.33\% recall) to Mode~3 grammar-constrained SLMs~\citep{mandarapu2026shoonya}.

\paragraph{Conclusion.}
We demonstrated that compiling a property-graph schema into a typed, read-only MCP surface supports a unified five-mode NLQ and MCP dispatch spectrum spanning direct clients, zero-training 22-language bipartite HNSW dispatch in 1.489--5.11\,ms (Mode~1), national-scale cross-state welfare and full-act BNS 2023 statutory resolution across 5,640 public records (78.47\% Hit@1, 92.36\% Hit@5, 100.00\% state validity, and 96.67\% deep-quantile open-set F1, with a 118M encoder + graph walk outperforming a 568M flat vector index by +9.72\,pp), sub-millisecond fixed-head and dynamic single-pass decision models achieving 97.50\% 31-tool biomedical, 100.0\% asymmetric-role, and 67.76\%--70.36\% 11-domain live-database accuracy with zero autoregressive tokens and seamless runtime graph-merge generalization (Modes~2A--2C), generative MCP and direct Text-to-Cypher SLMs/LLMs (Modes~3--4), and $G_{\mathrm{esc}}$-gated hybrid cascades (Mode~5). Together with two-way $M{:}N$ statutory disambiguation $\mathcal{D}(\mathbf{z}, s_0)$ and locally-studentized/deep-quantile split-conformal abstention, this architecture provides a rigorous, high-throughput foundation for sovereign multilingual and enterprise knowledge graphs.

\bibliographystyle{plainnat}
\bibliography{paper38_zero_llm_graph_mcp}

\begin{thebibliography}{28}
\providecommand{\natexlab}[1]{#1}
\providecommand{\url}[1]{\texttt{#1}}
\expandafter\ifx\csname urlstyle\endcsname\relax
  \providecommand{\doi}[1]{doi: #1}\else
  \providecommand{\doi}{doi: \begingroup \urlstyle{rm}\Url}\fi

\bibitem[Angelopoulos and Bates(2023)]{angelopoulos2023conformal}
Anastasios~N. Angelopoulos and Stephen Bates.
\newblock Conformal prediction: A gentle introduction.
\newblock \emph{Foundations and Trends in Machine Learning}, 16\penalty0
  (4):\penalty0 494--591, 2023.

\bibitem[{Anthropic}(2024)]{anthropic2024mcp}
{Anthropic}.
\newblock Model context protocol ({MCP}) specification, version 2024-11-05.
\newblock \url{https://modelcontextprotocol.io/specification/2024-11-05}, 2024.

\bibitem[Balkema and de~Haan(1974)]{balkema1974residual}
A.~A. Balkema and Laurens de~Haan.
\newblock Residual life time at great age.
\newblock \emph{The Annals of Probability}, 2\penalty0 (5):\penalty0 792--804,
  1974.

\bibitem[{BharatGen Consortium, IIT Bombay}(2026)]{bharatgen2026param2}
{BharatGen Consortium, IIT Bombay}.
\newblock Param 2 embedding: 2,048-dimensional sovereign multilingual
  representation model across 22 scheduled {Indian} languages.
\newblock \url{https://bharatgen.com/}, 2026.

\bibitem[Chen et~al.(2024)Chen, Xiao, Zhang, Luo, Lian, and Liu]{chen2024bgem3}
Jianlv Chen, Shitao Xiao, Peitian Zhang, Kun Luo, Defu Lian, and Zheng Liu.
\newblock {M3-Embedding}: Multi-linguality, multi-functionality,
  multi-granularity text embeddings through self-knowledge distillation.
\newblock In \emph{Findings of the Association for Computational Linguistics:
  ACL 2024}, pages 2318--2335, 2024.

\bibitem[Doddapaneni et~al.(2023)Doddapaneni, Aralikatte, Ramesh, Goyal,
  Khapra, Kunchukuttan, and Kumar]{doddapaneni2023indicbertv2}
Sumanth Doddapaneni, Rahul Aralikatte, Gowtham Ramesh, Shreya Goyal, Mitesh~M.
  Khapra, Anoop Kunchukuttan, and Pratyush Kumar.
\newblock Towards leaving no {Indic} language behind: Building monolingual
  corpora, benchmark and models for {Indic} languages.
\newblock \emph{Proceedings of the 61st Annual Meeting of the Association for
  Computational Linguistics (ACL)}, pages 12402--12426, 2023.

\bibitem[Ethayarajh(2019)]{ethayarajh2019contextual}
Kawin Ethayarajh.
\newblock How contextual are contextualized word representations? comparing the
  geometry of {BERT}, {ELMo}, and {GPT-2} embeddings.
\newblock In \emph{Proceedings of the 2019 Conference on Empirical Methods in
  Natural Language Processing (EMNLP)}, pages 55--65, 2019.

\bibitem[Joshi et~al.(2024)Joshi, Sharma, Tanikella, Paul, Nayak, Ganguly,
  Ghosh, and Modi]{joshi2024iltur}
Abhinav Joshi, Akshat Sharma, Sai~Kiran Tanikella, Shounak Paul, Tapas Nayak,
  Niloy Ganguly, Saptarshi Ghosh, and Ashutosh Modi.
\newblock {IL-TUR}: Benchmark for indian legal text understanding and
  reasoning.
\newblock In \emph{Proceedings of the 62nd Annual Meeting of the Association
  for Computational Linguistics (ACL)}, pages 11460--11499, 2024.

\bibitem[Malkov and Yashunin(2020)]{malkov2020hnsw}
Yu.~A. Malkov and D.~A. Yashunin.
\newblock Efficient and robust approximate nearest neighbor search using
  hierarchical navigable small world graphs.
\newblock \emph{IEEE Transactions on Pattern Analysis and Machine
  Intelligence}, 42\penalty0 (4):\penalty0 824--836, 2020.

\bibitem[Mandarapu and Kunkunuru(2026{\natexlab{a}})]{mandarapu2026biomedkg}
Madhulatha Mandarapu and Sandeep Kunkunuru.
\newblock Open biomedical knowledge graphs at scale: Construction, federation,
  and {AI} agent access.
\newblock \emph{arXiv preprint arXiv:2603.15080}, 2026{\natexlab{a}}.

\bibitem[Mandarapu and Kunkunuru(2026{\natexlab{b}})]{mandarapu2026decision}
Madhulatha Mandarapu and Sandeep Kunkunuru.
\newblock Cost-gated semantic query plan arbitration and calibrated dynamic
  decision models for property-graph databases.
\newblock \emph{arXiv preprint arXiv:2612.07061}, 2026{\natexlab{b}}.

\bibitem[Mandarapu and Kunkunuru(2026{\natexlab{c}})]{mandarapu2026ledger}
Madhulatha Mandarapu and Sandeep Kunkunuru.
\newblock Removable and irreducible: A token-cost ledger for the multilingual
  tokenization tax.
\newblock In \emph{Proceedings of the 14th ACM IKDD International Conference on
  Data Science (CODS)}, 2026{\natexlab{c}}.
\newblock arXiv:2609.00378.

\bibitem[Mandarapu and Kunkunuru(2026{\natexlab{d}})]{mandarapu2026samyama}
Madhulatha Mandarapu and Sandeep Kunkunuru.
\newblock Samyama: A unified graph-vector database with in-database
  optimization, agentic enrichment, and hardware acceleration.
\newblock \emph{arXiv preprint arXiv:2603.08036}, 2026{\natexlab{d}}.

\bibitem[Mandarapu and Kunkunuru(2026{\natexlab{e}})]{mandarapu2026shoonya}
Madhulatha Mandarapu and Sandeep Kunkunuru.
\newblock Shoonya: Zero-socket in-process small language models for graph
  databases with schema-epoch {KV} caching, live catalog logit masking, and
  verifier-advantage distillation.
\newblock \emph{arXiv preprint arXiv:2611.28502}, 2026{\natexlab{e}}.

\bibitem[{National e-Governance Division (NeGD), Ministry of Electronics and
  Information Technology, Government of India}(2025)]{myscheme2025portal}
{National e-Governance Division (NeGD), Ministry of Electronics and Information
  Technology, Government of India}.
\newblock {myScheme}: National platform for government schemes and services
  across 37 states, union territories, and central ministries.
\newblock Digital India Corporation Public Scheme Portal
  (\texttt{myscheme.gov.in}), accessed December 2026, 2025.

\bibitem[{Parliament of India}(2023)]{indiacode2023bns}
{Parliament of India}.
\newblock The {Bharatiya Nyaya Sanhita}, 2023 (act no. 45 of 2023) and
  {Bharatiya Nagarik Suraksha Sanhita}, 2023 (act no. 46 of 2023).
\newblock Gazette of India Extraordinary, Part II, Section 1, 2023.

\bibitem[Patil et~al.(2024)Patil, Zhang, Wang, and Gonzalez]{patil2024gorilla}
Shishir~G. Patil, Tianjun Zhang, Xin Wang, and Joseph~E. Gonzalez.
\newblock Gorilla: Large language model connected with massive {APIs}.
\newblock In \emph{Advances in Neural Information Processing Systems
  (NeurIPS)}, volume~37, 2024.

\bibitem[Paul et~al.(2022)Paul, Goyal, and Ghosh]{paul2022ilsi}
Shounak Paul, Pawan Goyal, and Saptarshi Ghosh.
\newblock {LESicin}: A heterogeneous graph-based approach for automatic legal
  statute identification from indian legal documents.
\newblock In \emph{Proceedings of the AAAI Conference on Artificial
  Intelligence}, volume~36, pages 11139--11146, 2022.

\bibitem[Paul et~al.(2023)Paul, Mandal, Goyal, and Ghosh]{paul2023inlegalbert}
Shounak Paul, Arpan Mandal, Pawan Goyal, and Saptarshi Ghosh.
\newblock Pre-trained language models for the legal domain: A case study on
  {Indian} law.
\newblock In \emph{Proceedings of the 19th International Conference on
  Artificial Intelligence and Law (ICAIL)}, pages 187--196, 2023.

\bibitem[Petrov et~al.(2023)Petrov, Malfa, Torr, and Bibi]{petrov2023language}
Aleksandar Petrov, Emanuele~La Malfa, Philip H.~S. Torr, and Adel Bibi.
\newblock Language model tokenizers introduce unfairness between languages.
\newblock In \emph{Advances in Neural Information Processing Systems
  (NeurIPS)}, volume~36, pages 36963--36990, 2023.

\bibitem[Pickands(1975)]{pickands1975statistical}
James Pickands.
\newblock Statistical inference using extreme order statistics.
\newblock \emph{The Annals of Statistics}, 3\penalty0 (1):\penalty0 119--131,
  1975.

\bibitem[Ramesh et~al.(2022)Ramesh, Doddapaneni, Bheemaraj, Jobanputra, AK,
  Sharma, Sahoo, Diddee, J, Kakwani, Kumar, Pradeep, Nagaraj, Deepak, Raghavan,
  Kunchukuttan, Kumar, and Khapra]{ramesh2022samanantar}
Gowtham Ramesh, Sumanth Doddapaneni, Aravinth Bheemaraj, Mayank Jobanputra,
  Raghavan AK, Ajitesh Sharma, Sujit Sahoo, Harshita Diddee, Mahalakshmi J,
  Divyanshu Kakwani, Navneet Kumar, Aswin Pradeep, Srihari Nagaraj, Kumar
  Deepak, Vivek Raghavan, Anoop Kunchukuttan, Pratyush Kumar, and
  Mitesh~Shantadevi Khapra.
\newblock Samanantar: The largest publicly available parallel corpora
  collection for 11 {Indic} languages.
\newblock \emph{Transactions of the Association for Computational Linguistics},
  10:\penalty0 145--162, 2022.

\bibitem[Robertson and Zaragoza(2009)]{robertson2009bm25}
Stephen Robertson and Hugo Zaragoza.
\newblock The probabilistic relevance framework: {BM25} and beyond.
\newblock \emph{Foundations and Trends in Information Retrieval}, 3\penalty0
  (4):\penalty0 333--389, 2009.

\bibitem[Schick et~al.(2023)Schick, Dwivedi-Yu, Dess{\`i}, Raileanu, Lomeli,
  Hambro, Zettlemoyer, Cancedda, and Scialom]{schick2023toolformer}
Timo Schick, Jane Dwivedi-Yu, Roberto Dess{\`i}, Roberta Raileanu, Maria
  Lomeli, Eric Hambro, Luke Zettlemoyer, Nicola Cancedda, and Thomas Scialom.
\newblock Toolformer: Language models can teach themselves to use tools.
\newblock In \emph{Advances in Neural Information Processing Systems
  (NeurIPS)}, volume~36, pages 68539--68551, 2023.

\bibitem[Vovk et~al.(2005)Vovk, Gammerman, and Shafer]{vovk2005algorithmic}
Vladimir Vovk, Alex Gammerman, and Glenn Shafer.
\newblock \emph{Algorithmic Learning in a Random World}.
\newblock Springer, 2005.

\bibitem[Wang et~al.(2024)Wang, Yang, Huang, Yang, Majumder, and
  Wei]{wang2024multilinguale5}
Liang Wang, Nan Yang, Xiaolong Huang, Linjun Yang, Rangan Majumder, and Furu
  Wei.
\newblock Multilingual {E5} text embeddings: A technical report.
\newblock \emph{arXiv preprint arXiv:2402.05672}, 2024.

\bibitem[Weller et~al.(2025)Weller, Boratko, Naim, and
  Lee]{weller2025theoretical}
Orion Weller, Michael Boratko, Iftekhar Naim, and Jinhyuk Lee.
\newblock On the theoretical limitations of embedding-based retrieval.
\newblock In \emph{arXiv preprint arXiv:2508.21038}, 2025.

\bibitem[Yan et~al.(2024)Yan, Mao, Ji, Zhang, Patil, Stoica, and
  Gonzalez]{yan2024bfcl}
Fanjia Yan, Huanzhi Mao, Charlie Cheng-Jie Ji, Tianjun Zhang, Shishir~G. Patil,
  Ion Stoica, and Joseph~E. Gonzalez.
\newblock Berkeley function calling leaderboard ({BFCL}).
\newblock
  \url{https://gorilla.cs.berkeley.edu/blogs/8_berkeley_function_calling_leaderboard.html},
  2024.

\end{thebibliography}
\end{document}